\documentclass[10pt,twocolumn,letterpaper]{article}

\usepackage[pagenumbers]{cvpr}

\usepackage{adjustbox}
\usepackage{multirow}
\usepackage{colortbl}
\usepackage{amsthm}
\usepackage{stfloats}
\usepackage{afterpage}
\usepackage{marvosym}
\usepackage{fontawesome5}
\usepackage{microtype}

\newtheorem{theorem}{Theorem}
\newtheorem{lemma}{Lemma}

\definecolor{cvprblue}{rgb}{0.21,0.49,0.74}
\usepackage[pagebackref,breaklinks,colorlinks,allcolors=cvprblue]{hyperref}

\def\confName{CVPR}
\def\confYear{2027}
\colorlet{grey}{gray}
\definecolor{isabelline}{HTML}{EAEAEA}
\definecolor{lightblue}{HTML}{E6F1FF}
\definecolor{midgreen}{HTML}{2E8B57}
\definecolor{projblue}{HTML}{1B528C}

\newcommand{\projecturl}{https://inmem.pages.dev}

\title{InMem: Your VLM Already Knows What to Remember in Streaming Video}

\author{
Jingyang Chen$^{1,*,\dagger}$ \quad
Chao Huang$^{2,*}$ \quad
Xianming Hu$^{3,*}$ \quad
Shaojie Zhang$^{4}$ \quad
Ruoceng Zhang$^{4}$ \\
Jie Zhang$^{1}$ \quad
Kai Zhang$^{3,\text{\Letter}}$ \quad
Pei Fu$^{4,\text{\Letter}}$ \quad
Jian Luan$^{4}$ \\
{\normalsize
$^{1}$Fudan University \quad
$^{2}$University of Rochester \quad
$^{3}$East China Normal University \quad
$^{4}$MiLM Plus, Xiaomi Inc.
}\\[1pt]
{\normalsize \href{\projecturl}{{\color{projblue}\faGlobe}\hspace{4.5pt}\textbf{\color{projblue}Project Page:}\hspace{4pt}{\color{cvprblue}\textbf{\texttt{\projecturl}}}}}
}

\begin{document}
\maketitle
\begingroup
\renewcommand\thefootnote{}%
\begin{NoHyper}
\footnotetext{$^{*}$Equal contribution. $^{\text{\Letter}}$Corresponding authors. $^{\dagger}$Work done during an internship at Xiaomi.}%
\end{NoHyper}
\addtocounter{footnote}{-1}%
\endgroup
\begin{abstract}
Streaming video understanding requires retaining visual history before future queries are known and identifying relevant evidence once they arrive.
We present \textbf{InMem}, a framework that uses a frozen answering model's forward representations to organize history and backward prediction signals to guide evidence selection.
During streaming, InMem detects event transitions in decoder hidden states and groups frames into event blocks with compact low-resolution caches.
At query time, integrated gradients estimate each block's contribution to answer predictions and guide selection under a fixed visual token budget.
For multiple-choice queries, attribution differences across candidate answers favor blocks that distinguish competing hypotheses.
The same model then revisits selected source frames at higher spatial resolution with denser temporal sampling to confirm or revise its preliminary prediction.
InMem thus couples compact memory with detailed evidence processing, requiring neither auxiliary representation or retrieval models nor backbone updates.
Across three streaming video benchmarks and two backbones, InMem achieves the highest overall accuracy among the evaluated training-free memory baselines on StreamArena historical retrospection and S-EMBER.
Ablations support the use of decoder representations and prediction attribution for memory organization and evidence selection.
\end{abstract}

\section{Introduction}
\label{sec:intro}

\begin{figure}[!t]
    \centering
    \includegraphics[width=0.96\columnwidth]{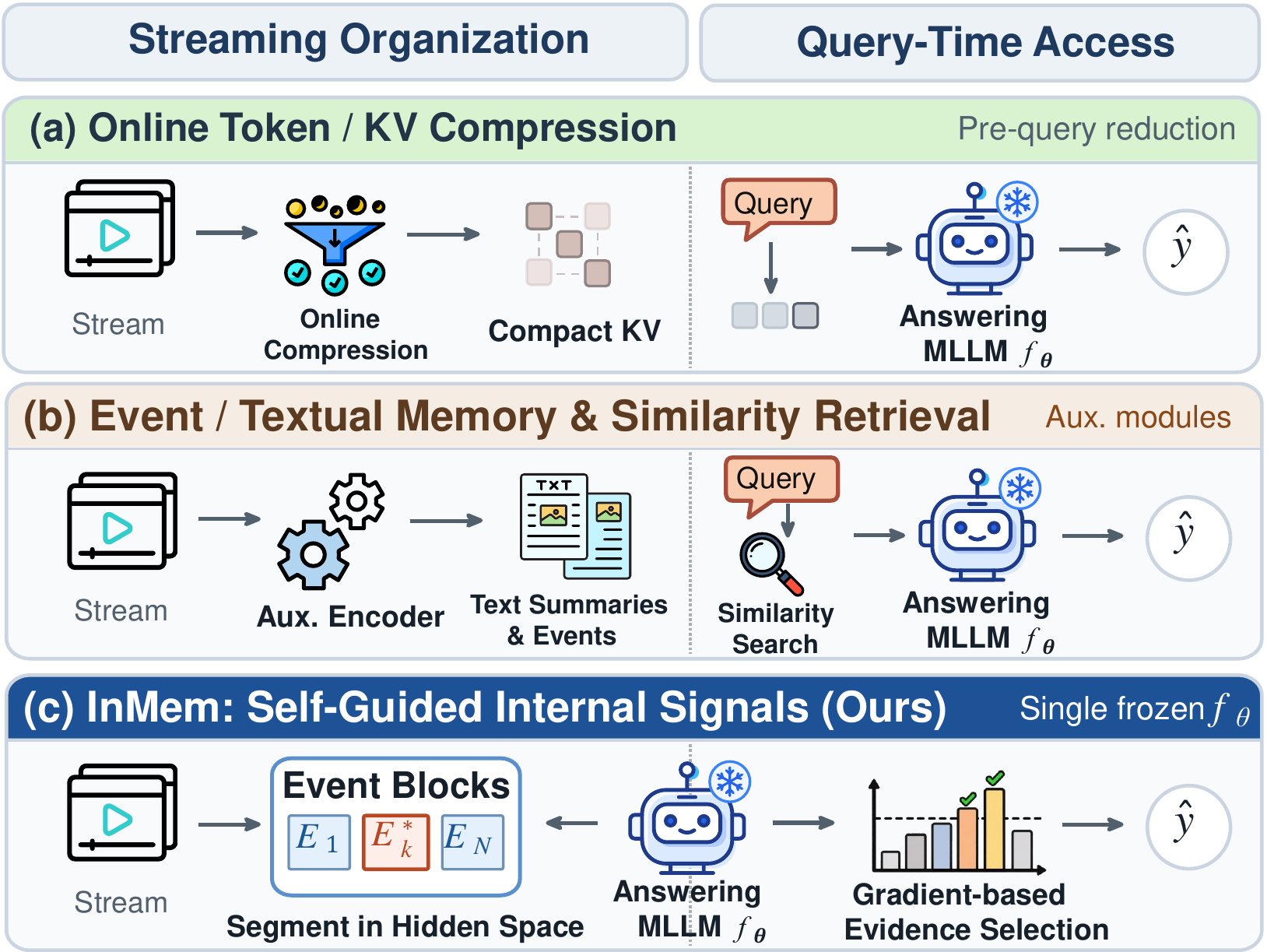}
    \caption{\textbf{Three paradigms for streaming video memory.}}
    \label{fig:teaser}
    \vspace{-0.5em}
\end{figure}

Streaming video understanding requires preserving visual history before knowing which questions it will need to answer~\cite{videollmonline,ovobench2025,streamarena2026,sember2026}.
Under a bounded memory budget, the system must decide what to retain even though each observation's relevance depends on a future query.
Unlike offline video QA, that query is unavailable to guide compression and retrieval~\cite{videotree2025,aks2025, Zhang_2025_ICCV}.
A brief action or small object that seems unimportant when it arrives may become indispensable to a later question.
The system must therefore organize history before the query and select evidence after it arrives, preserving the cues needed to revisit useful observations.

As shown in~\cref{fig:teaser}, existing approaches compress visual tokens or KV caches online~\cite{flashvstream,streamforest,hermes,fluxmem,cords2026}, or organize observations into event segments and textual memories for similarity-based retrieval or agentic search~\cite{oasis,dhsm,vam2026,streamscout2026}.
Some pipelines employ auxiliary visual encoders, captioning models, or retrieval components~\cite{eventcausalrag2026,xie2026streamrag,qu2026latentstream}.
These tools provide useful abstractions, but text summaries can omit visual details, and query-segment similarity does not directly measure a segment's effect on the answering model's prediction.
Meanwhile, the answering model already produces contextual hidden states while observing video and prediction signals when processing a query.
Can these internal signals also guide the organization and access of streaming memory?
We investigate this question by bringing both tasks within the frozen answering model, without auxiliary representation or retrieval models.

In this paper, we introduce \textbf{InMem}, which uses two built-in signals: forward hidden states to organize history and backward gradients to guide evidence selection.
During streaming, InMem reuses decoder hidden states to identify event transitions.
However, we observe that raw visual-token states are dominated by a backbone-specific component shared across observations, which can obscure the changes that signal these transitions.
This motivates centering the states to remove the shared component and normalizing them to account for unequal channel scales.
InMem groups frames into event blocks based on persistent changes in the resulting representations and stores each block in a compact, low-resolution cache for query-time assessment.
This design follows a resource allocation hypothesis: \emph{locating evidence may require less representational fidelity than answering from it}.
A coarse representation may identify when an object was handled, while reading its label requires closer inspection.
Compact memory must therefore preserve localization cues, while query-time selection concentrates detailed processing on relevant blocks.
We consider a setting in which selected source observations remain available for reinspection.

At query time, InMem uses integrated gradients (IG)~\cite{sundararajan2017ig} to estimate how historical blocks influence preliminary answer predictions.
Attributing a single low-resolution answer can favor evidence that reinforces an initial mistake.
For multiple-choice queries, we instead compare attribution across candidate answers and prioritize blocks that distinguish competing hypotheses, rather than only those supporting the initial preferred answer.
For open-ended queries, we attribute preliminary answer elements generated by the model.
The resulting scores define an additive surrogate objective for selecting an evidence mask under a fixed visual token budget.
The same frozen model then revisits selected blocks at higher spatial resolution with denser temporal sampling, allowing detailed evidence to confirm or correct its preliminary prediction.
Here, attribution measures model sensitivity and guides evidence access; selection requires no ground-truth answer and leaves backbone weights unchanged.

We evaluate InMem on OVO-Bench~\cite{ovobench2025}, StreamArena~\cite{streamarena2026}, and S-EMBER~\cite{sember2026} with Qwen2.5-VL-7B~\cite{qwen25vl} and Qwen3-VL-8B~\cite{qwen3vl}.
InMem achieves the highest overall accuracy among the evaluated training-free memory baselines on StreamArena historical retrospection and S-EMBER for both backbones, while OVO-Bench performance varies across tasks.
Representation and selection ablations further support using processed decoder states and prediction attribution for streaming memory.
Our contributions are:
\begin{itemize}
    \item We investigate history organization and evidence access using the answering model's own representations and prediction signals, without auxiliary representation or retrieval models.
    \item We introduce InMem, combining decoder-space event organization, attribution-based evidence-mask selection, and high-resolution verification within one frozen MLLM.
    \item We evaluate this approach across three streaming benchmarks and two backbones, with ablations examining internal representations and evidence selection, and analyses of decoder depth and attribution budgets.
\end{itemize}

\section{Related Work}
\label{sec:related_work}

\noindent\textbf{Organizing Streaming History Before Queries.}
Before a query arrives, some streaming methods compress historical observations into bounded KV caches or recurrent latent states, as in HERMES~\cite{hermes} and related token-compression pipelines~\cite{flashvstream,wang2025videollamb,fluxmem}.
Other methods organize history around events or entities, including hierarchical event summaries in OASIS~\cite{oasis}, entity-centered text graphs in D-HSM~\cite{dhsm}, and multi-level memory indices~\cite{xie2026streamrag,li2026memo} built with captioning or auxiliary perception modules.
Closest to our approach are methods that structure streaming memory directly from internal model signals.
SelectStream~\cite{ge2026selectstream} uses change signals from vision-projector embeddings and attention to decide when to partition windows, consolidating past segments into a fixed-capacity latent graph without replaying frames.
ShallowStream~\cite{hao2026shallowstream} builds an online index from the answering model's shallow-layer KV caches and selects segments from shallow signals before running deeper layers to answer.
Yet these methods leave the semantic representations in the language model's middle and deeper layers unexplored.

\noindent\textbf{Selecting Historical Evidence at Query Time.}
Once a query arrives, a streaming system must decide which historical segments to inspect under a bounded token budget.
Some methods answer directly from retrieved KV segments~\cite{di2025rekv,chen2026streamkv} or progressively evolved latent tokens~\cite{qu2026latentstream}, avoiding frame reloading at the cost of losing fine-grained visual details omitted during streaming compression.
Coarse-to-fine methods instead use compact memory to locate candidate history and then reload detailed frames~\cite{lu2026vista,jiang2026cofie}.
In particular, Vista~\cite{lu2026vista} keeps compressed scene tokens in GPU memory to locate relevant scenes and recalls the original full-resolution frames from CPU memory, deciding where to look from query-to-scene matching scores.
Closer to our motivation, offline long-video QA methods such as HypoKFS~\cite{hu2026hypokfs} and PACE~\cite{xu2026pace} seek evidence that distinguishes candidate answers: HypoKFS forms hypotheses from sparse frames and uses an external image-text matcher to score frames against each hypothesis and compare competing options.
While Vista already recalls high-resolution frames and HypoKFS already compares candidate answers, query-to-scene matching and external image-text scores do not measure how a historical segment shifts the answering model's own predictions.

\section{Method}
\label{sec:method}

\begin{figure*}[!t]
    \centering
    \includegraphics[width=0.92\linewidth]{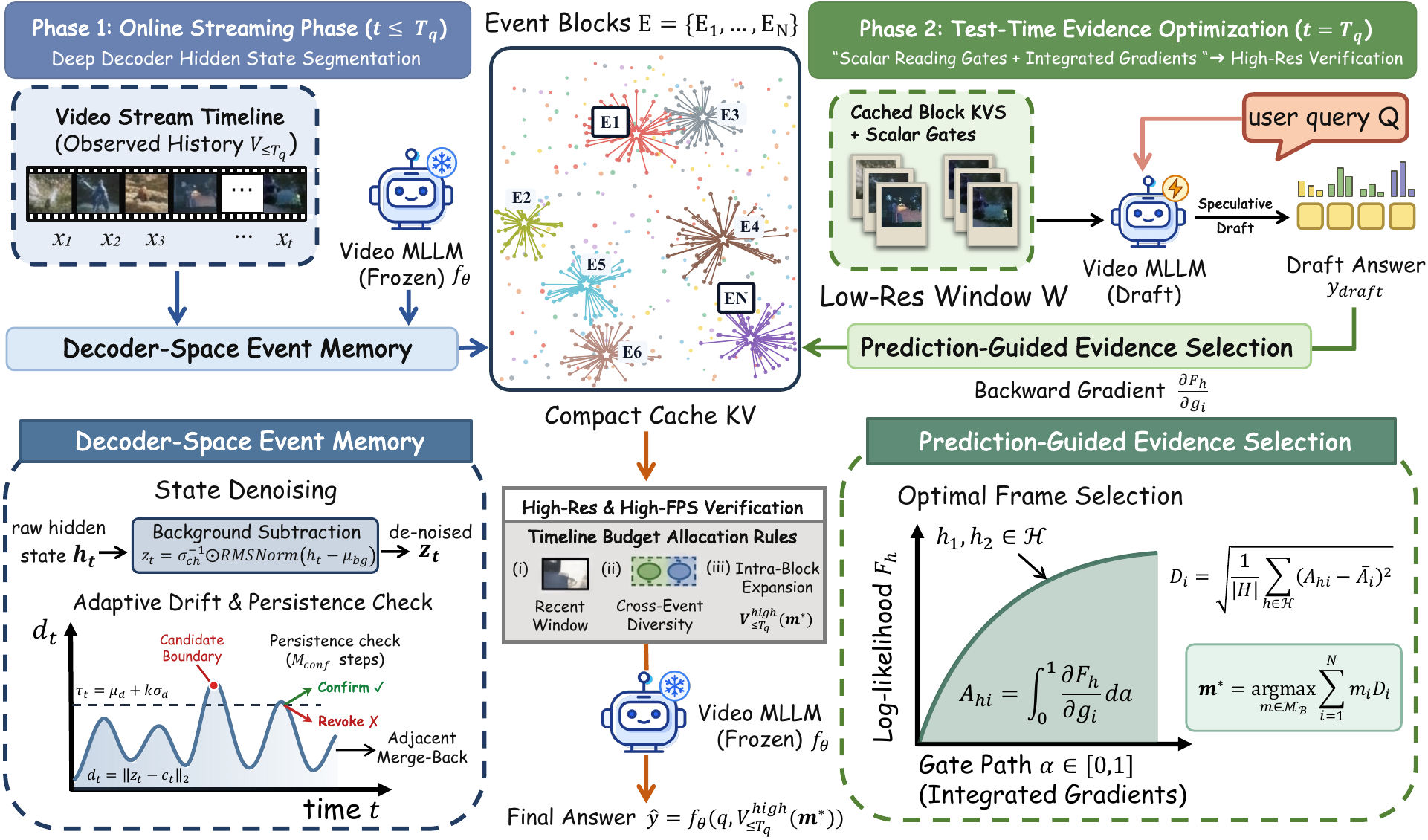}
    \caption{\textbf{Overview of InMem.} Forward decoder states organize streaming history, and query-conditioned gradients select evidence. The same frozen MLLM revisits selected source frames at higher spatial resolution with denser temporal sampling for final answering.}
    \label{fig:pipeline}
\end{figure*}

\subsection{Unified Streaming Memory Framework}
\label{sec:method_overview}

\noindent\textbf{Setting.}
We consider streaming video QA, where history is processed before a query $q$ arrives and answers use only observations available at that time~\cite{videollmonline,ovobench2025}.
Source frames remain accessible for reinspection.
We distinguish retained KV-cache storage, the low-resolution scoring context, and the final visual token budget $\mathcal{B}$; source-frame storage is accounted for separately.

\noindent\textbf{Overview.}
InMem uses one frozen MLLM $f_\theta$ to organize history, select evidence, and answer the query, without auxiliary representation or retrieval models (\cref{tab:system_overview}).
During streaming, processed decoder states identify event blocks $E_i$, each associated with a low-resolution KV cache and a source-frame interval (\cref{sec:method_streaming}).
At query time, prediction gradients through the cached events yield attribution scores that guide evidence selection (\cref{sec:method_draft}).
Selected intervals are then resampled at higher spatial resolution with denser temporal sampling for answering under $\mathcal{B}$ (\cref{sec:method_verify}).
Event blocks connect the stages: their caches support selection, while their intervals locate the source frames for detailed processing.

\begin{table}[!t]
    \centering
    \footnotesize
    \setlength{\tabcolsep}{2.5pt}
    \renewcommand{\arraystretch}{1.05}
    \caption{\textbf{Streaming memory designs.} We compare stored representations and query-time evidence selection. Extra model: a separate representation or retrieval model ($\checkmark$: required; --: none). Direct cache reuse involves no explicit retrieval.}
    \label{tab:system_overview}
    \begin{tabular}{@{}l >{\raggedright\arraybackslash}p{0.27\columnwidth} >{\raggedright\arraybackslash}p{0.30\columnwidth} c@{}}
        \toprule
        \multicolumn{1}{@{}c}{Method} & \multicolumn{1}{c}{\begin{tabular}[c]{@{}c@{}}Memory\\representation\end{tabular}} & \multicolumn{1}{c}{Evidence selection} & \begin{tabular}[c]{@{}c@{}}Extra\\model\end{tabular} \\
        \midrule
        HERMES~\cite{hermes} & Layer-wise KV & Direct cache reuse & -- \\
        OASIS~\cite{oasis} & Event summaries & Intent-guided retrieval & $\checkmark$ \\
        D-HSM~\cite{dhsm} & Entity text graph & Embedding + graph retrieval & $\checkmark$ \\
        \textbf{InMem} & Event KV caches & Prediction attribution & -- \\
        \bottomrule
    \end{tabular}
    \vspace{-0.5em}
\end{table}

\subsection{Decoder-Space Event Memory}
\label{sec:method_streaming}

The streaming stage produces temporal event blocks with low-resolution KV caches and source-frame intervals for later reinspection.
We organize these blocks using decoder hidden states already produced by $f_\theta$, so history construction shares the answering model's representation space.
We make an interesting observation: raw visual-token hidden states in an MLLM carry a strong backbone-specific common offset whose removal before $\mathrm{RMSNorm}$ immediately surfaces readable visual semantics under logit-lens projection (\cref{sec:suppl_common_offset}), whereas retaining this offset alongside unequal channel scales obscures event transitions.
At step $t$, we average-pool the $M_t$ visual token states from an intermediate-to-deep decoder layer $l_{\mathrm{repr}}$ and process the resulting frame representation:
\begin{equation}
\begin{aligned}
    h_t &= \frac{1}{M_t}\sum_{j=1}^{M_t}\mathbf{H}_{t,j}^{(l_{\mathrm{repr}})}, \\
    z_t &= \boldsymbol{\sigma}_{\mathrm{ch}}^{-1}\odot\mathrm{RMSNorm}(h_t-\mu_{\mathrm{bg}}).
\end{aligned}
    \label{eq:frame_hidden}
\end{equation}
Here, $\mu_{\mathrm{bg}}$ and $\boldsymbol{\sigma}_{\mathrm{ch}}$ are estimated once offline per backbone on an unlabeled multi-domain, multi-scene video corpus and kept frozen; subtracting $\mu_{\mathrm{bg}}$ removes this common offset to isolate clean semantic variations for event segmentation, while RMS normalization and $\boldsymbol{\sigma}_{\mathrm{ch}}$ reduce channel scale imbalance.

\begin{figure*}[!t]
    \centering
    \includegraphics[width=0.88\linewidth]{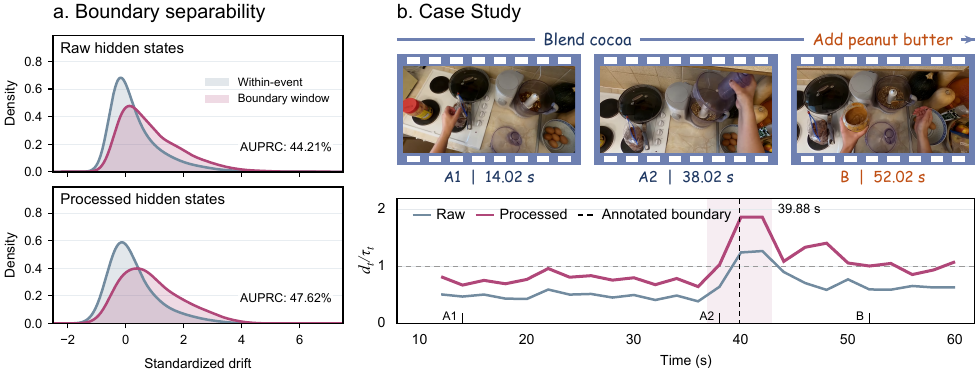}
    \caption{\textbf{Effect of decoder-state processing (Eq.~\ref{eq:frame_hidden}).}
    (a) Standardized drift distributions show clearer separation between within-event steps and boundary windows after state processing (\cref{eq:frame_hidden}).
    (b) Case study of a transition from \emph{Blend cocoa} to \emph{Add peanut butter} in a static scene: processed states produce a sharper peak around the event boundary than raw states.}
    \label{fig:decoder_processing_analysis}
\end{figure*}

The analysis in \cref{fig:decoder_processing_analysis} combines aggregate boundary separability with an annotated event timeline to examine how this processing changes the transition signal.

To obtain stable event boundaries from $z_t$, we combine three rules.
\textbf{Adaptive drift detection} compares each state with a centroid $c_t$ of the latest $W_c$ accepted steps in the active segment:
\begin{equation}
    d_t=\|z_t-c_t\|_2>\tau_t,\qquad
    \tau_t=\mu_d+\kappa\sigma_d,
    \label{eq:semantic_drift}
\end{equation}
where $\mu_d$ and $\sigma_d$ are running statistics of accepted in-segment distances.
\textbf{Persistence confirmation} freezes the centroid and threshold at a candidate boundary and confirms a split only when the next $M_{\mathrm{conf}}$ steps also exceed that threshold; otherwise, the candidate is revoked without updating the distance statistics.
\textbf{Adjacent merge-back} consolidates neighboring segments to reduce fragmentation.
Each resulting block $E_i$ retains a source-frame interval $[s_i,e_i]$ and a compact cache $\mathrm{KV}(E_i)$.
These blocks provide common units for query-time scoring and subsequent resampling.

\subsection{Prediction-Guided Evidence Selection}
\label{sec:method_draft}

At query time, we assess how access to each cached event affects the frozen model's answer predictions.
The low-resolution scoring context determines which retained events can be assessed directly.
This supplies a model-specific selection signal beyond query--segment similarity.
For multiple-choice questions, attributing only the initially preferred answer may reinforce a low-resolution perceptual mistake.
We instead score each candidate hypothesis $h\in\mathcal{H}$ and prioritize events whose attributions differ across candidates.
For open-ended questions, we use preliminary answer elements generated from the low-resolution context.

\noindent\textbf{Gated access and integrated gradients.}
Let $\mathcal{E}=\{E_1,\dots,E_N\}$ denote the events available in the active scoring context.
We attach a continuous reading gate $g_i\in[0,1]$ to each event's cached visual tokens, forming $g=(g_1,\dots,g_N)^\top\in[0,1]^N$.
For a text token $u$ attending to a visual token $v\in E_i$, the attention weight is proportional to
$g_i\exp(\mathbf{q}_u^\top\mathbf{k}_v/\sqrt{d_k})$.
This is implemented with a log-attention bias $\beta_v=\log g_i$: full access corresponds to $g_i=1$, and access vanishes as $g_i\to0$.
For each hypothesis, the attribution target is the gated log-likelihood
$F_h(g)=\log p_\theta(h\mid q,\mathrm{KV}(\mathcal{E});g)$.
We integrate gate gradients (IG) along the shared path $g=\alpha\mathbf{1}$~\cite{sundararajan2017ig}:
\begin{equation}
\begin{aligned}
    A_{hi}&=\int_0^1\left.\frac{\partial F_h}{\partial g_i}\right|_{g=\alpha\mathbf{1}}d\alpha \\
    &\approx\frac{1}{K_{\mathrm{IG}}}\sum_{k=1}^{K_{\mathrm{IG}}}\frac{1}{\alpha_k}
    \sum_{v\in E_i}\left.\frac{\partial F_h}{\partial\beta_v}\right|_{g=\alpha_k\mathbf{1}}.
\end{aligned}
    \label{eq:ig_attr}
\end{equation}
The quadrature points use $\alpha_k>0$ to avoid evaluating $\log0$.
The exact path integral decomposes the score change between full access and the zero-access limit; finite quadrature approximates this decomposition.
The resulting $A_{hi}$ measures sensitivity of the model's prediction to event access.

\noindent\textbf{Discriminative event scores.}
For multiple-choice queries, we measure attribution variation across candidate answers:
\begin{equation}
    D_i=\sqrt{\frac{1}{|\mathcal{H}|}\sum_{h\in\mathcal{H}}(A_{hi}-\bar A_i)^2},\qquad
    \bar A_i=\frac{1}{|\mathcal{H}|}\sum_{h\in\mathcal{H}}A_{hi}.
    \label{eq:disc_score}
\end{equation}
Events that shift all candidate scores equally receive little weight, while events that distinguish candidates receive larger scores, including those favoring alternatives to the initial prediction.
Under an additive attribution surrogate, the sum of omitted event scores upper-bounds the perturbation of mean-centered candidate scores; the derivation is given in the supplementary material.
A binary mask $m=(m_1,\dots,m_N)^\top\in\{0,1\}^N$ indicates whether each event $E_i$ is selected for reinspection ($m_i=1$).
With no ground-truth answer available at test time, we use these scores to define a budget-constrained surrogate objective:
\begin{equation}
    \underset{m\in\mathcal{M}_{\mathcal{B}}}{\operatorname{maximize}}
    \quad\sum_{i=1}^{N}m_iD_i,
    \label{eq:surrogate_opt}
\end{equation}
where $\mathcal{M}_{\mathcal{B}}$ contains binary masks feasible under the answer budget and allocation rules below.
The objective preserves candidate distinctions in the surrogate; it does not guarantee the correct answer or an exact optimum of the nonlinear model.
For open-ended queries, the model generates a brief list of answer elements $h_{\mathrm{draft}}$ and uses $D_i=A_{h_{\mathrm{draft}},i}$ instead of cross-candidate variation.
Selection adapts evidence access to the current query through attribution and budget allocation, with backbone weights frozen.
We additionally explore propagating attribution from selected seed events to earlier history outside the active scoring context in the supplementary material.

\subsection{High-Resolution Evidence Allocation and Answering}
\label{sec:method_verify}

Event scores guide which source frames receive the final visual token budget $\mathcal{B}$.
Selecting only the highest-scoring events can concentrate frames within one prolonged activity and omit the immediate query context.
We therefore apply three allocation rules:
\textbf{recent-window reservation} retains a compact window immediately before the query;
\textbf{cross-event diversity} spreads historical selection across distinct event regions;
and \textbf{intra-block expansion} samples frames more densely within selected intervals $[s_i,e_i]$ as the token budget permits.
These rules turn event priorities into a feasible evidence mask and frame allocation.

We then retrieve the selected source frames in chronological order and process them at higher spatial resolution with denser temporal sampling (up to the 1~fps stream rate, compared with sparse archived event representatives) using the same frozen $f_\theta$.
This concentrates detailed perception on selected evidence, exposing cues such as object appearance, text, and brief interactions that may be unclear in the low-resolution caches.
The resulting visual input and query produce the final answer, which can confirm or revise the preliminary prediction.

\section{Experiments}
\label{sec:experiments}
\begin{table*}[!t]
    \centering
    \footnotesize
    \setlength{\tabcolsep}{1.7pt}
    \renewcommand{\arraystretch}{1.12}
    \setlength{\aboverulesep}{0.2ex}
    \setlength{\belowrulesep}{0.2ex}
    \caption{\textbf{Main results on OVO-Bench (BT), StreamArena (HR), and S-EMBER.} All scores are accuracies (\%, $\uparrow$). Blocks marked $^{\dagger}$ are evaluated by us under causal video-only inputs; training-based entries cite published native-setting scores where available and are evaluated from official checkpoints otherwise (\cref{sec:suppl_impl_baselines}). \textbf{Bold} / \underline{underline}: 1st / 2nd within each $^{\dagger}$ group.}
    \label{tab:main}
    \begin{adjustbox}{max width=\linewidth}
        \begin{tabular}{@{}l c c *{3}{c} >{\columncolor{white}[\tabcolsep][\dimexpr5pt-\tabcolsep\relax]}c @{\hspace{5pt}} *{4}{c} >{\columncolor{white}[\tabcolsep][\dimexpr5pt-\tabcolsep\relax]}c @{\hspace{5pt}} *{9}{c}@{}}
            \toprule
            \multirow{2}{*}{Method} & \multirow{2}{*}{Size} & \multirow{2}{*}{Frames} & \multicolumn{4}{c}{\textbf{OVO-Bench: BT}} & \multicolumn{5}{c}{\textbf{StreamArena: HR}} & \multicolumn{9}{c}{\textbf{S-EMBER: MCQ}} \\
            \cmidrule(lr){4-7}\cmidrule(lr){8-12}\cmidrule(l){13-21}
            & & & EPM & ASI & HLD & \textbf{Avg.} & L1 & L2 & L3 & L4 & \textbf{All} & LT & SA & COE & VDR & TOR & TD & OC & SAR & \textbf{All} \\
            \midrule
\rowcolor{isabelline}
\multicolumn{21}{c}{\textit{Open-source Online MLLMs (Training-Based)}} \\
\midrule
Flash-VStream~\cite{flashvstream}~\textsubscript{\textcolor{grey}{[ICCV 2025]}} & 7B & 1~fps & 39.1 & 37.2 & 5.9 & 27.4 & 15.5 & 13.0 & 11.4 & 5.5 & 11.6 & 24.7 & 21.9 & 12.0 & 37.2 & 23.7 & 32.7 & 20.9 & 12.2 & 24.9 \\
StreamForest~\cite{streamforest}~\textsubscript{\textcolor{grey}{[NeurIPS 2025]}} & 7B & 1~fps & 58.9 & 64.9 & 32.3 & 52.0 & 19.3 & 13.6 & 14.1 & 11.0 & 14.4 & 38.9 & 37.7 & 22.9 & 54.8 & 29.5 & 33.0 & 34.3 & 15.2 & 35.0 \\
VST~\cite{vst}~\textsubscript{\textcolor{grey}{[ECCV 2026]}} & 7B & 2~fps & 56.9 & 64.9 & 48.4 & 56.7 & 22.1 & 24.8 & 23.2 & 11.6 & 21.2 & 24.9 & 31.8 & 15.7 & 46.9 & 30.7 & 30.6 & 30.8 & 12.8 & 29.2 \\
ThinkStream~\cite{thinkstream}~\textsubscript{\textcolor{grey}{[ECCV 2026]}} & 3B & 2~fps & 53.9 & 59.5 & 43.6 & 52.3 & 12.2 & 7.9 & 5.4 & 4.4 & 7.5 & 20.4 & 22.7 & 18.4 & 38.0 & 26.8 & 33.3 & 27.2 & 11.5 & 26.4 \\
\midrule
\rowcolor{isabelline}
\multicolumn{21}{c}{\textit{Training-Free Memory on Qwen2.5-VL-7B~\cite{qwen25vl}$^{\dagger}$}} \\
\midrule
SimpleStream~\cite{simplestream}~\textsubscript{\textcolor{grey}{[arXiv 2026]}} & 7B & 4 & \textbf{53.5} & 60.8 & 40.3 & 51.6 & 8.3 & 7.0 & 3.3 & 1.1 & 5.2 & 14.0 & 17.6 & 6.8 & 20.9 & 25.4 & 30.2 & \textbf{37.1} & 11.5 & 19.8 \\
OASIS~\cite{oasis}~\textsubscript{\textcolor{grey}{[CVPR 2026]}} & 7B & 2~fps & 42.1 & 57.4 & \underline{62.9} & \underline{54.1} & 7.7 & 1.8 & 0.5 & 1.1 & 2.6 & 17.4 & 21.5 & 9.8 & 27.2 & 21.4 & 21.0 & 29.9 & \textbf{12.4} & 19.9 \\
FluxMem~\cite{fluxmem}~\textsubscript{\textcolor{grey}{[CVPR 2026]}} & 7B & 1~fps & 50.5 & 62.2 & 26.3 & 46.3 & \textbf{18.2} & \underline{10.9} & \underline{6.5} & 6.0 & \underline{10.5} & 26.2 & \underline{30.8} & \textbf{17.3} & \underline{50.5} & \textbf{28.5} & \underline{34.0} & 24.7 & 10.8 & \underline{30.2} \\
HERMES~\cite{hermes}~\textsubscript{\textcolor{grey}{[ACL 2026]}} & 7B & 0.5~fps & 48.8 & 60.1 & 33.3 & 47.4 & 11.0 & 8.8 & 3.8 & 1.6 & 6.7 & 21.6 & 27.8 & 15.1 & \underline{50.5} & 26.6 & 33.6 & 27.7 & 11.0 & 29.1 \\
D-HSM~\cite{dhsm}~\textsubscript{\textcolor{grey}{[EMNLP Findings 2026]}} & 7B & 4 + text & 51.2 & 60.8 & \textbf{64.0} & \textbf{58.7} & 6.1 & 2.7 & 2.2 & 3.3 & 3.4 & 15.4 & 16.0 & 9.0 & 25.4 & 20.4 & 28.3 & \underline{32.6} & 12.0 & 20.1 \\
CoRDS~\cite{cords2026}~\textsubscript{\textcolor{grey}{[NeurIPS 2026]}} & 7B & 2~fps & 50.8 & \underline{63.5} & 31.7 & 48.7 & 12.7 & 10.6 & \underline{6.5} & \underline{6.6} & 9.4 & \underline{26.6} & 28.0 & 15.7 & 42.2 & 26.4 & 33.8 & 23.6 & \textbf{12.4} & 27.9 \\
\rowcolor{lightblue}
\textbf{Ours} & 7B & $\le$1~fps & \underline{51.9} & \textbf{66.2} & 34.9 & 51.0 & \underline{13.8} & \textbf{15.8} & \textbf{14.7} & \textbf{11.0} & \textbf{14.1} & \textbf{29.3} & \textbf{32.5} & \underline{15.9} & \textbf{55.6} & \underline{27.6} & \textbf{35.6} & 25.9 & 9.7 & \textbf{31.7} \\
\midrule
\rowcolor{isabelline}
\multicolumn{21}{c}{\textit{Training-Free Memory on Qwen3-VL-8B~\cite{qwen3vl}$^{\dagger}$}} \\
\midrule
SimpleStream~\cite{simplestream}~\textsubscript{\textcolor{grey}{[arXiv 2026]}} & 8B & 4 & 51.5 & 58.1 & 52.7 & 54.1 & 6.6 & 5.2 & 3.3 & 2.2 & 4.4 & 13.8 & 17.4 & 4.9 & 19.5 & 22.7 & 18.1 & 36.8 & 11.6 & 16.5 \\
OASIS~\cite{oasis}~\textsubscript{\textcolor{grey}{[CVPR 2026]}} & 8B & 2~fps & 56.6 & 67.6 & \underline{54.8} & 59.7 & 17.7 & 14.2 & \underline{11.4} & \underline{9.3} & 13.3 & 25.0 & 29.1 & 16.1 & 48.8 & 28.7 & 25.3 & \textbf{37.7} & \textbf{16.8} & 29.0 \\
FluxMem~\cite{fluxmem}~\textsubscript{\textcolor{grey}{[CVPR 2026]}} & 8B & 1~fps & \underline{59.9} & 66.9 & 22.6 & 49.8 & 18.8 & 10.0 & 4.9 & 4.9 & 9.7 & 35.4 & \underline{41.6} & \textbf{18.5} & \underline{58.0} & \underline{36.5} & 37.5 & 36.2 & 13.8 & \underline{36.2} \\
HERMES~\cite{hermes}~\textsubscript{\textcolor{grey}{[ACL 2026]}} & 8B & 0.5~fps & 58.6 & 65.5 & 22.6 & 48.9 & 19.9 & 12.7 & 8.7 & \underline{9.3} & 12.7 & 26.6 & 31.5 & 14.4 & 52.6 & 32.6 & 35.0 & \underline{37.3} & 12.4 & 31.7 \\
D-HSM~\cite{dhsm}~\textsubscript{\textcolor{grey}{[EMNLP Findings 2026]}} & 8B & 4 + text & 53.9 & 60.8 & \textbf{70.4} & \textbf{61.7} & 8.3 & 6.1 & 3.3 & 2.7 & 5.2 & 15.0 & 16.5 & 6.6 & 27.6 & 21.0 & 19.1 & 34.7 & 11.7 & 18.4 \\
CoRDS~\cite{cords2026}~\textsubscript{\textcolor{grey}{[NeurIPS 2026]}} & 8B & 2~fps & \underline{59.9} & \textbf{69.6} & 19.9 & 49.8 & \underline{21.0} & \underline{17.3} & 8.2 & \underline{9.3} & \underline{14.5} & \underline{37.7} & 37.6 & \underline{17.6} & 50.5 & 32.8 & \textbf{40.8} & 37.0 & \underline{16.1} & 35.1 \\
\rowcolor{lightblue}
\textbf{Ours} & 8B & $\le$1~fps & \textbf{60.3} & \underline{68.9} & 51.1 & \underline{60.1} & \textbf{23.2} & \textbf{24.5} & \textbf{16.3} & \textbf{14.8} & \textbf{20.5} & \textbf{41.7} & \textbf{43.0} & 16.7 & \textbf{62.4} & \textbf{38.4} & \underline{39.5} & 34.6 & 14.7 & \textbf{38.0} \\
\bottomrule
        \end{tabular}
    \end{adjustbox}
\end{table*}

\subsection{Experimental Setup}
\label{sec:exp_setup}
\noindent\textbf{Benchmarks and metrics.}
Because StreamingBench~\cite{streamingbench} and the real-time suites of OVO-Bench~\cite{ovobench2025} are largely solvable from a short recent window~\cite{simplestream}, we evaluate genuine historical memory on OVO-Bench backward tracing (BT), StreamArena historical retrospection (HR)~\cite{streamarena2026}, and S-EMBER~\cite{sember2026} (\cref{tab:main}).
OVO-Bench BT covers episodic memory (EPM), action sequence identification (ASI), and hallucination detection (HLD), reported by per-task accuracy and macro-average (Avg.).
StreamArena HR comprises 877 open-ended English video-only questions across four evidence-to-query horizons L1--L4 ($\le$5, 5--15, 15--30, and $>$30~min), judged by Gemini 3.1 Pro~\cite{google2026gemini31pro} with overall accuracy (All).
S-EMBER contains 9,448 five-way multiple-choice questions across eight egocentric memory categories, reported by per-category and question-weighted overall accuracy (All).
For intermediate stages, we report event-boundary F1@3s and Recall on Ego4D Goal-Step~\cite{song2023ego4d,grauman2022ego4d}, and evidence precision (Evid.\ Prec.) on S-EMBER, defined as the ratio of selected frames within benchmark-annotated evidence intervals to the answering frame budget.

\noindent\textbf{Backbones and baselines.}
On frozen Qwen2.5-VL-7B~\cite{qwen25vl} and Qwen3-VL-8B~\cite{qwen3vl}, we compare InMem under causal streaming inputs (\cref{tab:main}) against SimpleStream~\cite{simplestream}, online cache-compression methods (FluxMem~\cite{fluxmem}, HERMES~\cite{hermes}, and CoRDS~\cite{cords2026}), and summary- or graph-retrieval methods (OASIS~\cite{oasis} and D-HSM~\cite{dhsm}).
Crucially, SimpleStream views only the four latest frames without historical memory, serving as a memory-free reference to separate short-window shortcuts from long-term retention.
For reference, \cref{tab:main} also lists four training-based online MLLMs under their native settings (Flash-VStream~\cite{flashvstream}, StreamForest~\cite{streamforest}, VST~\cite{vst}, and ThinkStream~\cite{thinkstream}).
All implementation details, budget-alignment rules, and baseline protocols are provided in \cref{sec:suppl_impl}.

\subsection{Main Results}
\label{sec:exp_main}

\noindent\textbf{Overall performance across benchmarks.}
As shown in \cref{tab:main}, InMem delivers strong overall performance across all three benchmarks, with particularly clear advantages on strongly memory-dependent tasks such as StreamArena HR and S-EMBER, where the memory-free SimpleStream drops to $\le$5.2\% and near-random $\le$19.8\%.
Within each training-free backbone group, InMem achieves the highest overall accuracy on both StreamArena HR at 14.1\% and 20.5\% and S-EMBER at 31.7\% and 38.0\%, outperforming the strongest online compression baselines FluxMem and CoRDS by up to +6.0\% on StreamArena HR and +1.8\% on S-EMBER, while also reaching 60.1\% overall on OVO-Bench BT with Qwen3-VL-8B.
Despite requiring no training, InMem with Qwen3-VL-8B matches or outperforms the listed training-based online MLLMs on most tasks, surpassing the strongest training-based baselines VST (56.7\%) on OVO-Bench BT and StreamForest (35.0\%) on S-EMBER, while closely approaching the 2~fps VST (21.2\%) on StreamArena HR.

\noindent\textbf{Analysis on long-term memory subtasks.}
Across all three benchmarks, InMem's gains are concentrated on subtasks demanding long-term retention and fine-grained visual recall, where pre-query token compression discards details and text summaries lose visual specificity.
On the historical retrieval and temporal ordering subtasks of OVO-Bench BT, InMem leads on Qwen2.5-VL-7B in ASI (66.2\%) and ranks first among memory-based methods in EPM (51.9\%), and on Qwen3-VL-8B achieves the highest EPM in \cref{tab:main} (60.3\%) and second-highest ASI (68.9\%), outperforming OASIS, D-HSM, and all training-based models on both subtasks.
On StreamArena HR, InMem ranks first among training-free methods on L2--L4 with Qwen2.5-VL-7B and across all horizons L1--L4 with Qwen3-VL-8B; at the longest horizon L4 ($>$30~min), where online compression and retrieval baselines stay at or below 9.3\%, InMem reaches 11.0\% and 14.8\% and exceeds all training-based MLLMs ($\le$11.6\%).
Similarly, on S-EMBER, reloading high-resolution source frames yields clear gains on Location Trace at 29.3\% and 41.7\% and Visual Detail Recall at 55.6\% and 62.4\%, improving over the runner-up FluxMem by up to +4.0\% and +5.1\% and surpassing the strongest training-based model StreamForest with Qwen3-VL-8B.

\subsection{Ablation Studies}
\label{sec:exp_ablation}
\begin{table}[!t]
    \centering
    \footnotesize
    \setlength{\tabcolsep}{3.5pt}
    \renewcommand{\arraystretch}{1.12}
    \setlength{\aboverulesep}{0.2ex}
    \setlength{\belowrulesep}{0.2ex}
    \caption{\textbf{Streaming event representations} on Qwen3-VL-8B under a fixed memory budget and IG selector, reporting boundary F1@3s and Recall on Ego4D Goal-Step and QA accuracy on S-EMBER.}
    \label{tab:repr_comparison}
    \begin{adjustbox}{max width=\linewidth}
        \begin{tabular}{@{}l c cc c@{}}
            \toprule
            \multirow{2}{*}{Representation Source} & \multirow{2}{*}{\shortstack{Extra\\Params}} & \multicolumn{2}{c}{\textbf{Event Boundary}} & \textbf{S-EMBER} \\
            \cmidrule(lr){3-4}\cmidrule(l){5-5}
            & & F1 ($\uparrow$) & Rec. ($\uparrow$) & All ($\uparrow$) \\
            \midrule
            \rowcolor{isabelline}
            \multicolumn{5}{c}{\textit{Supervised Reference (Trained on Step Annotations)}} \\
            \midrule
            \textcolor{grey}{Linear Probe} & \textcolor{grey}{--} & \textcolor{grey}{37.6} & \textcolor{grey}{40.7} & \textcolor{grey}{37.3} \\
            \midrule
            \rowcolor{isabelline}
            \multicolumn{5}{c}{\textit{External Vision / Video Encoders (Zero-Shot)}} \\
            \midrule
            DINOv3~\cite{simeoni2026dinov3}~\textsubscript{\textcolor{grey}{[TMLR 2026]}} & 304M & 36.5 & \underline{32.8} & \underline{37.6} \\
            PE Core~\cite{bolya2025PerceptionEncoder}~\textsubscript{\textcolor{grey}{[NeurIPS 2025]}} & 317M & \underline{36.9} & 31.7 & 37.4 \\
            \midrule
            \rowcolor{isabelline}
            \multicolumn{5}{c}{\textit{Internal VLM Representations (Qwen3-VL-8B)}} \\
            \midrule
            ViT Representation & 0M & 35.4 & 32.6 & 37.5 \\
            ViT + Merge-Back & 0M & 30.2 & 23.1 & 37.3 \\
            \rowcolor{lightblue}
            \textbf{Ours} & \textbf{0M} & \textbf{37.7} & \textbf{35.5} & \textbf{38.0} \\
            \bottomrule
        \end{tabular}
    \end{adjustbox}
\end{table}

\noindent\textbf{Streaming event representation.}
In \cref{tab:repr_comparison}, our processed decoder states achieve the highest training-free boundary F1 (37.7\%) and Recall (35.5\%) on Ego4D Goal-Step and the best downstream S-EMBER accuracy (38.0\%) without extra parameters, outperforming standalone vision encoders DINOv3 ViT~\cite{simeoni2026dinov3} and PE Core~\cite{bolya2025PerceptionEncoder} that require 304M--317M parameters yet reach at most 36.9\% F1 and 37.6\% S-EMBER accuracy.
Within the frozen MLLM, moving from built-in ViT features to processed decoder states improves boundary F1 (+2.3\%), Recall (+2.9\%), and S-EMBER accuracy (+0.5\%), whereas applying adjacent merge-back directly to raw ViT features degrades F1 to 30.2\%, indicating that segment consolidation relies on the semantic decoder space rather than low-level visual features.
Furthermore, on Goal-Step, our training-free representation slightly surpasses the supervised Linear Probe~\cite{chen2020simclr} directly fitted to ground-truth step annotations in boundary F1 (37.7\% \vs 37.6\%), while outperforming it by +0.7\% when transferred to S-EMBER (37.3\%), where the data-fitted probe suffers from cross-domain generalization drop.

\begin{table}[!t]
    \centering
    \footnotesize
    \setlength{\tabcolsep}{3.5pt}
    \renewcommand{\arraystretch}{1.12}
    \setlength{\aboverulesep}{0.2ex}
    \setlength{\belowrulesep}{0.2ex}
    \caption{\textbf{Query-time frame selection} on S-EMBER with Qwen3-VL-8B using identical streaming event memory and high-resolution answering budget (up to 64 frames).}
    \label{tab:frame_selection}
    \begin{adjustbox}{max width=\linewidth}
        \begin{tabular}{@{}l c c c@{}}
            \toprule
            \multirow{2}{*}{Frame Selection Method} & \multirow{2}{*}{\shortstack{Selection\\Cost (s)}} & \textbf{Evid.\ Prec.} & \textbf{S-EMBER} \\
            \cmidrule(lr){3-3}\cmidrule(l){4-4}
            & & \% ($\uparrow$) & All ($\uparrow$) \\
            \midrule
            \rowcolor{isabelline}
            \multicolumn{4}{c}{\textit{Heuristic \& Associative Selection}} \\
            \midrule
            Uniform Sampling & -- & 27.7 & 31.2 \\
            Q-frame~\cite{Zhang_2025_ICCV}~\textsubscript{\textcolor{grey}{[ICCV 2025]}} & 6.26 & 37.3 & 35.7 \\
            DINOv3~\cite{simeoni2026dinov3}~\textsubscript{\textcolor{grey}{[TMLR 2026]}}  & 6.12 & 37.6 & 35.8 \\
            Attention Score & 0.75 & 33.2 & 35.4 \\
            \midrule
            \rowcolor{isabelline}
            \multicolumn{4}{c}{\textit{MLLM Direct Interval Prediction (Qwen3-VL-8B)}} \\
            \midrule
            Non-thinking & 1.87 & 35.9 & 33.9 \\
            Thinking (4096 token) & 95.07 & 9.6 & 11.4 \\
            \midrule
            \rowcolor{isabelline}
            \multicolumn{4}{c}{\textit{Test-Time Gradient Attribution}} \\
            \midrule
            Direct Gradient & 11.42 & \textbf{39.7} & \underline{37.5} \\
            \rowcolor{lightblue}
            \textbf{Ours} & 1.50 & \underline{38.8} & \textbf{38.0} \\
            \bottomrule
        \end{tabular}
    \end{adjustbox}
\end{table}

\noindent\textbf{Query-time frame selection.}
In \cref{tab:frame_selection}, under an identical event memory and 64-frame answering budget, both gradient attribution methods surpass all heuristic, similarity-matching, and prompting selectors on S-EMBER, with our method reaching 38.0\% and improving over query-agnostic Uniform Sampling by +6.8\%.
Among associative baselines, ranking cached tokens by internal forward Attention Score is fast (0.75~s) but reaches only 35.4\% accuracy, while matching queries and frames with standalone encoders in Q-frame~\cite{Zhang_2025_ICCV} and DINOv3~\cite{simeoni2026dinov3} Vision-Text Similarity caps at 35.8\% and requires over $4\times$ our selection latency ($>$6.1~s).
We also evaluate prompting Qwen3-VL-8B on the low-resolution cache to directly output relevant time intervals: Non-thinking mode reaches only 33.9\%, whereas Thinking mode under a 4096-token output limit often over-reasons without reaching a valid prediction before truncation, collapsing to 11.4\% while incurring a 95.07~s latency that is prohibitive for online streaming.
In contrast, test-time gradient attribution achieves both the highest evidence precision (38.8\%--39.7\%) and the best QA accuracy (37.5\%--38.0\%); while Direct Gradient backpropagates to intermediate visual hidden states at a high latency cost (11.42~s), our gated KV attribution scores cached visual KVs directly, accelerating selection by $7.6\times$ (1.50~s) and reaching 38.0\% on S-EMBER.

\subsection{Efficiency and Budget Analysis}
\label{sec:exp_efficiency}
\begin{table}[!t]
    \centering
    \footnotesize
    \setlength{\tabcolsep}{3.5pt}
    \renewcommand{\arraystretch}{1.12}
    \setlength{\aboverulesep}{0.2ex}
    \setlength{\belowrulesep}{0.2ex}
    \caption{\textbf{Early readout and layer exiting} on Qwen3-VL-8B (36 layers), reporting boundary F1 (\%) on Ego4D Goal-Step, S-EMBER accuracy (\%), and historical KV-cache storage.}
    \label{tab:layer_early_exit}
    \begin{adjustbox}{max width=\linewidth}
        \begin{tabular}{@{}l ccc c c c@{}}
            \toprule
            \multirow{2}{*}{Variant} & \multicolumn{3}{c}{\textbf{Layer Config}} & \textbf{Bound.} & \textbf{S-EMBER} & \textbf{Storage} \\
            \cmidrule(lr){2-4}\cmidrule(lr){5-5}\cmidrule(lr){6-6}\cmidrule(l){7-7}
            & $l_{\mathrm{repr}}$ & $l_{\mathrm{vis}}$ & $l_{\mathrm{draft}}$ & F1 ($\uparrow$) & All ($\uparrow$) & KV (MB) \\
            \midrule
            \rowcolor{isabelline}
            \multicolumn{7}{c}{\textit{(a) Streaming Phase: Early Readout \& Visual Token Exit ($l_{\mathrm{repr}}, l_{\mathrm{vis}}$)}} \\
            \midrule
            Baseline (Deep Readout) & 31 & 36 & 36 & 37.5 & 37.9 & 1830.9 \\
            + Early Readout & 17 & 36 & 36 & 37.7 & 38.1 & 1830.9 \\
            + Visual Exit (L24) & 17 & 24 & 36 & -- & 38.0 & 1279.3 \\
            + Visual Exit (L28) & 17 & 28 & 36 & -- & 38.2 & 1463.2 \\
            \midrule
            \rowcolor{isabelline}
            \multicolumn{7}{c}{\textit{(b) Query Phase: Draft Decoding Early Exit ($l_{\mathrm{draft}}$)}} \\
            \midrule
            \rowcolor{lightblue}
            \textbf{+ Draft Early Exit} & \textbf{17} & 24 & \textbf{30} & -- & 38.0 & 1250.0 \\
            \bottomrule
        \end{tabular}
    \end{adjustbox}
\end{table}

\noindent\textbf{Early exiting for compute and cache efficiency.}
Prior studies show that visual tokens in VLMs become largely redundant in upper layers once their cues are aggregated~\cite{chen2024fastv,xing2025conical}, while answer-discriminative signals already emerge several layers before the final head~\cite{schuster2022calm,chuang2024dola}.
Motivated by these findings, we explore layer-wise early exiting to reduce computation and memory usage during streaming memory construction and query-time attribution on Qwen3-VL-8B (\cref{tab:layer_early_exit}).
For streaming event segmentation (\cref{sec:method_streaming}), extracting frame representations at an earlier layer ($l_{\mathrm{repr}}=31\to 17$) slightly improves both boundary F1 and QA accuracy (+0.2\%) while avoiding deep-layer forward passes.
Meanwhile, since low-resolution KV caches serve solely to support query-time attribution (\cref{sec:method_draft}), we early-exit visual tokens at $l_{\mathrm{vis}}=24$ so only the first 24 visual layers are computed and cached, after which text tokens continue alone to an early decoder exit at $l_{\mathrm{draft}}=30$ during forward and backward attribution.
Together, these exits cut historical KV storage by 31.7\% without accuracy loss (+0.1\% on S-EMBER), reserving full 36-layer computation for final high-resolution answering.

\begin{table}[!t]
    \centering
    \footnotesize
    \setlength{\tabcolsep}{6pt}
    \renewcommand{\arraystretch}{1.12}
    \setlength{\aboverulesep}{0.2ex}
    \setlength{\belowrulesep}{0.2ex}
    \caption{\textbf{IG quadrature budget and node execution} with Qwen3-VL-8B on a single GPU ($B_{\mathrm{exec}}=1$ sequential \vs $B_{\mathrm{exec}}=K_{\mathrm{IG}}$ parallel), reporting S-EMBER accuracy, selection latency, and peak GPU memory.}
    \label{tab:budget_efficiency}
    \begin{adjustbox}{max width=\linewidth}
        \begin{tabular}{@{}l c c cc@{}}
            \toprule
            \multirow{2}{*}{Setting} & \textbf{Config} & \textbf{S-EMBER} & \multicolumn{2}{c}{\textbf{Efficiency}} \\
            \cmidrule(lr){2-2}\cmidrule(lr){3-3}\cmidrule(l){4-5}
            & $K_{\mathrm{IG}}$ & All ($\uparrow$) & Select. (s) & Mem. (GB) \\
            \midrule
            \rowcolor{isabelline}
            \multicolumn{5}{c}{\textit{Sequential IG Node Execution ($B_{\mathrm{exec}} = 1$)}} \\
            \midrule
            4-Point IG & 4 & \underline{38.0} & 1.77 & 59.27 \\
            \midrule
            \rowcolor{isabelline}
            \multicolumn{5}{c}{\textit{Parallel IG Node Execution ($B_{\mathrm{exec}} = K_{\mathrm{IG}}$)}} \\
            \midrule
            1-Point IG & 1 & 37.5 & 0.62 & 59.27 \\
            2-Point IG & 2 & 37.8 & 0.86 & 62.14 \\
            \rowcolor{lightblue}
            \textbf{4-Point IG} & \textbf{4} & \underline{38.0} & 1.50 & 65.58 \\
            8-Point IG & 8 & \textbf{38.1} & 2.67 & 72.48 \\
            \bottomrule
        \end{tabular}
    \end{adjustbox}
\end{table}

\begin{figure*}[!t]
    \centering
    \includegraphics[width=0.85\linewidth]{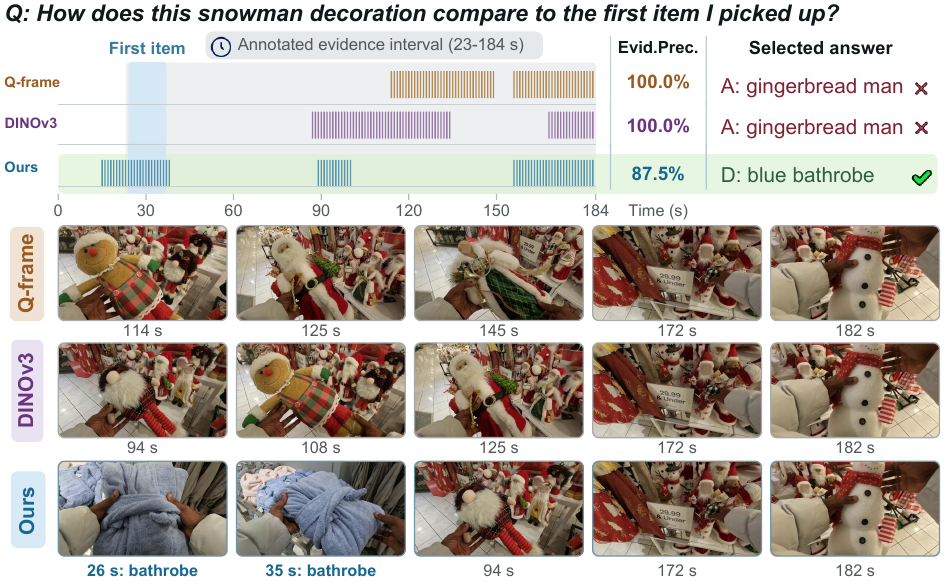}
    \caption{\textbf{Qualitative comparison of query-time frame selection on S-EMBER.}
    \textbf{Top:} Temporal distribution of all 64 selected frames (vertical ticks) along the 184~s stream, with blue shading marking the first item picked up and the gray bar indicating the benchmark-annotated evidence interval (23--184~s), alongside each method's Evid.\ Prec.\ and selected answer.
    \textbf{Bottom:} Five representative frames in chronological order sampled from the selected regions of each method; while Q-frame and DINOv3 crowd all 64 frames into later ornament browsing (100.0\% Evid.\ Prec.) and mistake the gingerbread man for the first item, our selector captures both the early blue bathrobe (26--35~s) and the final snowman (172--182~s) to answer correctly.}
    \label{fig:case_study}
\end{figure*}

\noindent\textbf{Attribution latency, memory, and budget trade-offs.}
In \cref{tab:budget_efficiency}, using fewer quadrature points $K_{\mathrm{IG}}$ accelerates frame selection (from 2.67~s at $K_{\mathrm{IG}}=8$ to 0.62~s at $K_{\mathrm{IG}}=1$), whereas overly sparse sampling lowers QA accuracy (37.5\% at $K_{\mathrm{IG}}=1$); halving $K_{\mathrm{IG}}$ from 8 to 4 cuts latency to 1.50~s with a negligible 0.1\% accuracy drop (38.1\% to 38.0\%), motivating $K_{\mathrm{IG}}=4$ as our default.
Moreover, batching the $K_{\mathrm{IG}}=4$ points in parallel rather than sequentially further speeds up selection (1.77~s to 1.50~s) by sharing cached visual KVs, at the cost of higher peak GPU memory (59.27~GB to 65.58~GB).

\subsection{Extended Experiments}
\label{sec:exp_extended}

\noindent\textbf{Out-of-window chain attribution.}
For ultra-long streams where early prerequisite events fall outside the active scoring window, we propagate attribution from top-scoring in-window seed blocks to earlier history via the chain rule of differentiation, recomputing local inter-event dependencies on demand at query time without storing streaming gradients.
Detailed formulations and out-of-window linking comparisons under a fixed active window are provided in \cref{sec:suppl_chain}.

\section{Case Study}
\label{sec:case_study}

\Cref{fig:case_study} visualizes query-time frame selection on an S-EMBER question asking how the snowman decoration at the end of the stream (182~s) compares to the first item picked up by the user.
Answering this query requires jointly recalling the earliest interaction with a blue bathrobe (26--35~s) and the final snowman inspection (172--182~s).
Because the query explicitly mentions a snowman decoration, similarity-based selectors Q-frame and DINOv3 concentrate all 64 frames within the later holiday-ornament browsing episodes (87--184~s); although every selected frame falls inside the broad annotated interval (23--184~s) to yield 100.0\% Evid.\ Prec., both baselines miss the early bathrobe entirely and mistake a later gingerbread man for the first item.
In contrast, by scoring event blocks via candidate-contrastive attribution and enforcing cross-event diversity alongside recent-window reservation, InMem retains both the early bathrobe event (26--35~s) and the current snowman (172--182~s), enabling the frozen MLLM to verify both objects at high resolution and select the correct answer.

\section{Conclusion}
\label{sec:conclusion}
We propose \textbf{InMem}, a training-free memory framework that uses a frozen MLLM's own forward hidden states to organize streaming history and backward gradients to revisit decisive visual evidence.
Specifically, InMem partitions incoming streams into calibrated decoder-space event blocks, scores cached blocks via gated integrated gradients to separate competing answer hypotheses, and reloads selected intervals at higher resolution under a fixed token budget.
Experiments across multiple streaming benchmarks and MLLM backbones show that InMem improves long-horizon historical recall and fine-grained video reasoning without auxiliary models or weight updates. 

\noindent\textbf{Future Work.} In future work, we will further explore how to exploit token redundancy for multi-point quadrature sampling within a single backward pass and achieve low-error gradient estimation at low precision for compatibility with mainstream inference frameworks.

\section*{Acknowledgements}
{\urlstyle{same}\Urlmuskip=0mu plus 1mu\relax
This paper uses the OVO-Bench (\url{https://github.com/JoeLeelyf/OVO-Bench}), StreamArena (\url{https://github.com/JIA-Lab-research/StreamArena}), and S-EMBER (\url{https://github.com/facebookresearch/S-EMBER}) datasets.
The authors confirm that all three datasets were used in this work solely for non-commercial academic research and not for any commercial activity.\par}

{
    \small
    \bibliographystyle{ieeenat_fullname}
    \bibliography{main}
}

\clearpage
\maketitlesupplementary
\appendix
\crefname{appendix}{Appendix}{Appendices}
\crefname{subappendix}{Appendix}{Appendices}
\setcounter{table}{0}
\setcounter{figure}{0}
\setcounter{equation}{0}
\setcounter{theorem}{0}
\setcounter{lemma}{0}
\renewcommand{\thetable}{S\arabic{table}}
\renewcommand{\thefigure}{S\arabic{figure}}
\renewcommand{\theequation}{S\arabic{equation}}
\renewcommand{\thetheorem}{S\arabic{theorem}}
\renewcommand{\thelemma}{S\arabic{lemma}}
\renewcommand{\theHtable}{S\arabic{table}}
\renewcommand{\theHfigure}{S\arabic{figure}}
\renewcommand{\theHequation}{S\arabic{equation}}
\renewcommand{\theHtheorem}{S\arabic{theorem}}
\renewcommand{\theHlemma}{S\arabic{lemma}}

\noindent This appendix provides supplementary details and analyses for InMem: \cref{sec:suppl_impl} details hyperparameters and baseline reproduction protocols; \cref{sec:suppl_extensions} examines two-hop out-of-window chain attribution and visual token budget scaling; \cref{sec:suppl_more_benchmarks} reports cross-family generalization on LLaVA-OneVision-2-8B, additional qualitative cases, and per-question FLOPs; and \cref{sec:suppl_contrast} gives the theoretical derivation and empirical error-recovery analysis of low-resolution attribution.

\section{Implementation and Baseline Details}
\label{sec:suppl_impl}

\subsection{Backbone and Pipeline Hyperparameters}
\label{sec:suppl_impl_hyperparams}
\Cref{tab:suppl_hyperparams} lists all default hyperparameters and backbone layer mappings.
Across streaming writing, query-time scoring, and high-resolution verification, active visual memory stays within FluxMem's cap~\cite{fluxmem}.
For $n$ frames resized to $H \times W$ (preserving the native aspect ratio aligned to multiples of the spatial patch stride $p$), two-frame temporal patch grouping produces $\lceil n / 2 \rceil \cdot (H / p) \cdot (W / p)$ visual tokens.
During streaming, the writer retains only a local working KV window and archives earlier history via event indices.
At query time, the scoring context combines dense recent two-frame units from the working window with archived event representatives, extending coverage beyond that local window.
For each archived event, we take its middle two-frame unit as the representative, where the within-event representation is stable.

In \cref{eq:frame_hidden}, the normalization statistics ($\mu_{\mathrm{bg}}$ and $\boldsymbol{\sigma}_{\mathrm{ch}}$, with variance shrinkage $0.5$) require no boundary or QA annotations and no learned parameters.
To capture the backbone-specific common offset without overfitting to any single dataset (\cref{sec:suppl_common_offset}), we estimate $\mu_{\mathrm{bg}}$ and $\boldsymbol{\sigma}_{\mathrm{ch}}$ once offline per backbone on an unlabeled multi-domain, multi-scene video corpus and keep them frozen across all evaluations.
For standalone event-boundary evaluation on Ego4D Goal-Step (\cref{fig:decoder_processing_analysis,tab:repr_comparison,tab:layer_early_exit}), boundary quality is evaluated on the Goal-Step validation split using $\pm 3$~s tolerance matching and pooled F1 and Recall; during streaming, non-adjacent recurring events are linked by centered cosine similarity (\cref{tab:suppl_hyperparams}).

During query-time attribution, visual tokens exit at layer $l_{\mathrm{vis}}$ while text tokens continue to layer $l_{\mathrm{draft}}$.
While \cref{eq:ig_attr} presents the standard uniform-step discretization ($1/K_{\mathrm{IG}}$), in practice we concentrate quadrature nodes near $\alpha \to 0$, where gated attention varies fastest, via the quartic change of variables $\alpha = s^4$ ($\mathrm{d}\alpha = 4s^3\,\mathrm{d}s$) on midpoint nodes $s_k = (k - \tfrac{1}{2})/K_{\mathrm{IG}}$ ($k = 1, \dots, K_{\mathrm{IG}}$, $\alpha_k = s_k^4$).
Replacing the uniform step $1/K_{\mathrm{IG}}$ with the resulting Jacobian weight $w_k = 4s_k^3/K_{\mathrm{IG}}$ yields the implemented quadrature:
\begin{equation}
    \widehat{A}_{hi}
    = \frac{1}{K_{\mathrm{IG}}} \sum_{k=1}^{K_{\mathrm{IG}}} \frac{4 s_k^3}{\alpha_k}
    \sum_{v \in E_i} \left.\frac{\partial F_h}{\partial \beta_v}\right|_{g=\alpha_k\mathbf{1}}.
    \label{eq:suppl_quartic_ig}
\end{equation}
We accumulate integrated-gradient backpropagation in FP32 for numerical stability while keeping backbone weights and cached KVs in BF16.
\begin{table}[!t]
    \centering
    \footnotesize
    \setlength{\tabcolsep}{3.0pt}
    \renewcommand{\arraystretch}{1.12}
    \setlength{\aboverulesep}{0.2ex}
    \setlength{\belowrulesep}{0.2ex}
    \caption{\textbf{Pipeline hyperparameters and backbone layer mapping} for Qwen3-VL-8B and Qwen2.5-VL-7B. Layer indices are 1-indexed; $p$ denotes the native spatial patch stride. Visual memory caps across all three stages (streaming writer, query-time scoring, and high-resolution answering) remain within FluxMem's cap~\cite{fluxmem}.}
    \label{tab:suppl_hyperparams}
    \begin{adjustbox}{max width=\linewidth}
        \begin{tabular}{@{}l cc@{}}
            \toprule
            \textbf{Hyperparameter} & \textbf{Qwen3-VL-8B} & \textbf{Qwen2.5-VL-7B} \\
            \midrule
            \rowcolor{isabelline}
            \multicolumn{3}{c}{\textit{Backbone Architecture \& Early-Exit Layers}} \\
            \midrule
            Total decoder layers ($L$) & 36 & 28 \\
            Spatial patch stride ($p$) & 32 & 28 \\
            Repr.\ readout layer ($l_{\mathrm{repr}}$) & 17 & 22 \\
            Visual KV exit depth ($l_{\mathrm{vis}}$) & 24 & 23 \\
            Scoring early-exit layer ($l_{\mathrm{draft}}$) & 30 & 27 \\
            \midrule
            \rowcolor{isabelline}
            \multicolumn{3}{c}{\textit{Streaming Writer \& Event Segmentation}} \\
            \midrule
            Sampling rate / unit size & 1~fps / 2 frames & 1~fps / 2 frames \\
            Streaming micro-batch & 4 units & 4 units \\
            Writer working KV window & Prefix + 32 units & Prefix + 32 units \\
            Low-res streaming pixels & $[16, 128]{\times}32^2$ & $[16, 128]{\times}28^2$ \\
            Norm.\ stats.\ ($\mu_{\mathrm{bg}}, \boldsymbol{\sigma}_{\mathrm{ch}}$) & \multicolumn{2}{c}{Frozen offline (unlabeled multi-domain corpus, shrink.\ 0.5)} \\
            Centroid ($W_c$) / drift stats window & 8 units / 30 samples & 8 units / 30 samples \\
            Drift threshold ($\kappa$) / confirm ($M_{\mathrm{conf}}$) & 1.0 / 2 units & 1.0 / 2 units \\
            Min.\ segment len.\ / min.\ drift samples & 3 units / 5 & 3 units / 5 \\
            Merge-back horizon / threshold mult. & onset + 6 units / 0.5 & onset + 6 units / 0.5 \\
            Non-adj.\ recurrence (centered cos.) & 0.22 & 0.22 \\
            \midrule
            \rowcolor{isabelline}
            \multicolumn{3}{c}{\textit{Query-Time Attribution \& Scoring Context}} \\
            \midrule
            Max scoring context (draft) & $\le 128$ units & $\le 128$ units \\
            IG points ($K_{\mathrm{IG}}$) / batch ($B_{\mathrm{exec}}$) & 4 / 4 & 4 / 4 \\
            Quadrature schedule ($\alpha_k$) & \multicolumn{2}{c}{$s_k^4,\; s_k{=}(k{-}0.5)/K_{\mathrm{IG}}$} \\
            Open-ended draft max tokens & 24 (greedy) & 24 (greedy) \\
            \midrule
            \rowcolor{isabelline}
            \multicolumn{3}{c}{\textit{High-Resolution Verification \& Runtime}} \\
            \midrule
            Max reloaded frames / pixels & $\le 64$ / $\le 512{\times}32^2$ & $\le 64$ / $\le 512{\times}28^2$ \\
            Frame split (recent + evidence) & $16 + 48$ ($\le 4$ reg.) & $16 + 48$ ($\le 4$ reg.) \\
            Final depth / max tokens (greedy) & 36 layers / 256 & 28 layers / 256 \\
            Precision (weights \& KV / IG bwd.) & BF16 / FP32 & BF16 / FP32 \\
            Profiling GPU & \multicolumn{2}{c}{Single NVIDIA H20} \\
            \bottomrule
        \end{tabular}
    \end{adjustbox}
\end{table}

\subsection{Baseline Reproduction Protocols}
\label{sec:suppl_impl_baselines}

\noindent\textbf{Causal benchmark and prompt protocol.}
All methods marked with $^{\dagger}$ in \cref{tab:main} run on identical frozen Qwen2.5-VL-7B~\cite{qwen25vl} and Qwen3-VL-8B~\cite{qwen3vl} checkpoints under strictly causal, video-only inputs.
Every prediction at query timestamp $T_q$ accesses only frames with $t \le T_q$, with no audio or subtitles.
Reproduced baselines and InMem share identical official task prompts and evaluation scripts on OVO-Bench backward tracing, StreamArena historical retrospection (using the official Gemini 3.1 Pro~\cite{google2026gemini31pro} judge prompt), and S-EMBER.
For the four training-based online MLLMs in \cref{tab:main} (Flash-VStream~\cite{flashvstream}, StreamForest~\cite{streamforest}, VST~\cite{vst}, and ThinkStream~\cite{thinkstream}), we cite published native-setting scores for OVO-Bench BT and for the StreamArena HR entries of StreamForest, VST, and ThinkStream.
Because prior work does not report S-EMBER scores for any of these four models or StreamArena HR scores for Flash-VStream, we evaluate those missing entries ourselves from each model's official checkpoint and codebase.

\noindent\textbf{Compared methods.}
\begin{figure*}[!t]
    \centering
    \includegraphics[width=\textwidth]{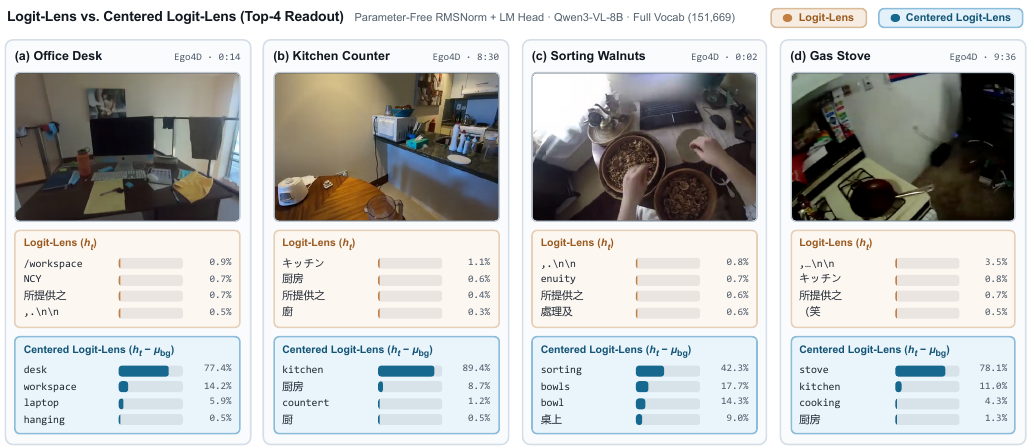}
    \caption{\textbf{Logit-lens \vs centered logit-lens top-4 vocabulary readout on Ego4D frames (Qwen3-VL-8B).} Projecting pooled visual-token states from a middle-to-late decoder layer through parameter-free $\mathrm{RMSNorm}$ and the language-modeling head (full 151,669-token vocabulary): standard logit-lens on raw states $h_t$ (top) produces flat, noisy tokens dominated by the shared offset, whereas centered logit-lens on $h_t - \mu_{\mathrm{bg}}$ (bottom) immediately surfaces high-confidence semantic tokens aligned with the objects, actions, and scenes in each frame.}
    \label{fig:suppl_common_offset}
\end{figure*}
We reproduce all six training-free baselines in \cref{tab:main} (SimpleStream~\cite{simplestream}, OASIS~\cite{oasis}, FluxMem~\cite{fluxmem}, HERMES~\cite{hermes}, D-HSM~\cite{dhsm}, and CoRDS~\cite{cords2026}) from their official codebases without ad-hoc tuning.
Each baseline keeps its published default settings, including its frame rate, pixel and memory budgets, and any built-in auxiliary modules.

\noindent\textbf{Ablation baselines.}
In \cref{tab:repr_comparison}, all representation variants share the same memory budget and downstream IG frame selector on Qwen3-VL-8B.
DINOv3~\cite{simeoni2026dinov3} (DINOv3-ViT-L/16, 304M) and PE Core~\cite{bolya2025PerceptionEncoder} (PE-Core-L14-336, 317M) run from their official implementations, while ViT Representation uses the backbone's built-in vision-encoder features.
The supervised Linear Probe~\cite{chen2020simclr} is trained on frozen layer-17 decoder hidden states ($l_{\mathrm{repr}}=17$) using ground-truth step boundary annotations from the Ego4D Goal-Step training split.
In \cref{tab:frame_selection}, all selectors operate on the same streaming event memory and 64-frame high-resolution answering budget on Qwen3-VL-8B.
Q-frame~\cite{Zhang_2025_ICCV} and DINOv3~\cite{simeoni2026dinov3} use their official implementations for query-frame matching.
The remaining three internal selectors run on the same frozen backbone: Attention Score averages attention weights across all query heads and decoder layers at the draft-answer token positions, and MLLM Direct Interval Prediction prompts the backbone in Non-thinking mode and in Thinking mode (capped at 4096 generated tokens).
Without path integration over gated KVs, Direct Gradient differentiates each candidate log-probability \wrt layer-18 visual hidden states $\mathbf{H}_v^{(18)}$, sums signed gradient--activation inner products within each block, and ranks blocks by their cross-candidate standard deviation (\cref{eq:disc_score}) without ground-truth labels.

\subsection{Analysis of Backbone-Specific Common Offset}
\label{sec:suppl_common_offset}

\noindent\textbf{Multi-domain corpus and offline estimation.}
To estimate the normalization statistics in \cref{eq:frame_hidden} without boundary or QA annotations, we assemble an unlabeled multi-domain, multi-scene calibration corpus disjoint from all evaluation splits, spanning diverse scenarios such as egocentric video (Ego4D), daily activities (ActivityNet), web videos (Video-MME), lectures (VideoMMMU), driving (BDD100K), and synthetic physics (CLEVRER).
For each frozen MLLM backbone, we extract pooled visual-token hidden states $h_t$ at layer $l_{\mathrm{repr}}$ over this corpus in a single offline pass, compute the corpus mean $\mu_{\mathrm{bg}}$ and variance-shrunk channel standard deviation $\boldsymbol{\sigma}_{\mathrm{ch}}$ (shrinkage $0.5$), and keep both statistics frozen across all downstream evaluations.

\noindent\textbf{Centered logit-lens semantic readout.}
Given a pooled visual-token hidden state $h_t \in \mathbb{R}^d$ from a middle-to-late decoder layer and the frozen language-modeling head $\mathbf{W}_{\mathrm{lm}}$, we define the standard \emph{logit-lens} and \emph{centered logit-lens} vocabulary distributions via parameter-free $\mathrm{RMSNorm}$ as
\begin{equation}
\begin{aligned}
    p_{\mathrm{lens}}(h_t) &= \operatorname{softmax}\!\left(\mathbf{W}_{\mathrm{lm}}\,\mathrm{RMSNorm}(h_t)\right), \\
    p_{\mathrm{cen}}(h_t) &= \operatorname{softmax}\!\left(\mathbf{W}_{\mathrm{lm}}\,\mathrm{RMSNorm}(h_t - \mu_{\mathrm{bg}})\right),
\end{aligned}
    \label{eq:suppl_centered_lens}
\end{equation}
where $\mathrm{RMSNorm}(x) = x / \sqrt{\tfrac{1}{d}\|x\|_2^2 + \varepsilon}$.
Under $p_{\mathrm{lens}}(h_t)$, projection is dominated by the shared backbone offset, yielding flat, noisy top-$k$ tokens (\cref{fig:suppl_common_offset}, top).
In contrast, $p_{\mathrm{cen}}(h_t)$ removes $\mu_{\mathrm{bg}}$ before normalization and immediately surfaces high-confidence, human-readable semantic tokens aligned with the objects, actions, and scenes in each frame (\cref{fig:suppl_common_offset}, bottom).
Because centering and $\mathrm{RMSNorm}$ already expose clean visual semantics inside the frozen decoder space, \cref{eq:frame_hidden} adopts the same transformation (followed by $\boldsymbol{\sigma}_{\mathrm{ch}}^{-1}$ to equalize residual channel scales) to construct frame representations for event segmentation.

\section{Extended Studies}
\label{sec:suppl_extensions}

\subsection{Out-of-Window Chain Attribution for Ultra-Long Streams}
\label{sec:suppl_chain}
\begin{figure*}[!t]
    \centering
    \includegraphics[width=\textwidth]{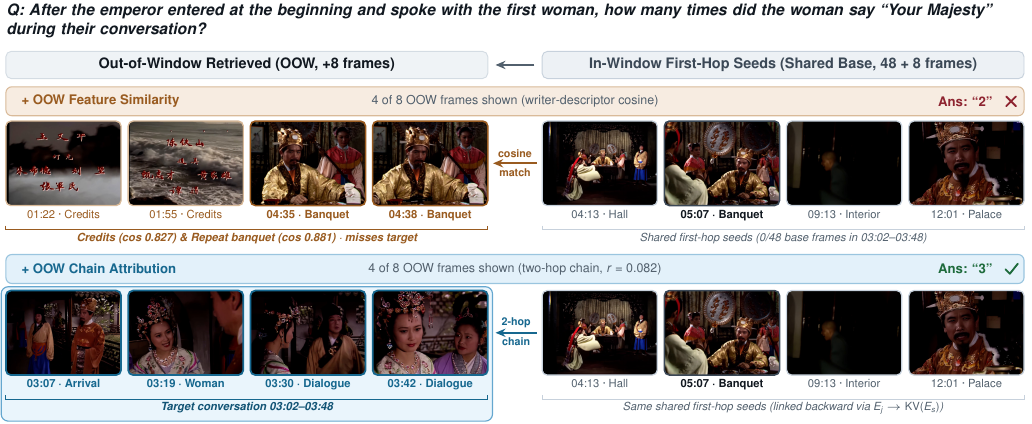}
    \caption{\textbf{Qualitative comparison of OOW history linking on a StreamArena HR L4 query (Qwen2.5-VL-7B).} Right: the shared in-window first-hop seeds, which miss the early target interval. Left: out-of-window (OOW) frames retrieved backward from those seeds by \textit{+ OOW Feature Similarity} (top) and our two-hop \textit{+ OOW Chain Attribution} (bottom). Compared with feature similarity, which retrieves visually repetitive scenes, our two-hop chain attribution more accurately locates the target OOW frames to produce the correct answer.}
    \label{fig:suppl_oow_case}
\end{figure*}
Direct integrated-gradient attribution is limited to events inside the active scoring context.
We therefore use single-hop attribution by default on OVO-Bench BT and S-EMBER, and enable two-hop chain attribution (\cref{sec:exp_extended}) only on StreamArena HR, where streams can exceed 30~min and push early cues outside the active window.
Below, we detail how this gated two-hop extension propagates attribution to out-of-window (OOW) history and evaluate it on the long-horizon splits L3 (15--30~min) and L4 ($>$30~min) under the same scoring context and 64-frame answering budget.

\noindent\textbf{Two-hop path-integrated formulation.}
Conceptually, two-hop chain attribution can be implemented by caching inter-event state gradients during streaming and applying the chain rule at query time.
However, because the query and seed blocks are unknown during streaming, eagerly storing pairwise gradients across all historical events incurs prohibitive memory overhead.
Trading a modest query-time latency overhead (\cref{tab:suppl_chain_retrieval}) for zero streaming gradient storage, we instead realize the same two-hop chain-rule propagation (\cref{sec:exp_extended}) via on-demand recomputation for only the selected seed blocks at query time (analogous to gradient checkpointing).
Let $\mathcal{S}$ index the top-$k$ in-window seed blocks ($k=4$, excluding $E_1$) ranked by signed first-hop attribution $A_{h_{\mathrm{draft}}, s}$ (\cref{sec:suppl_attr_open}).
Since cached streaming KVs are detached from the computation graph, for each seed $s \in \mathcal{S}$ we gate preceding blocks $E_j$ ($j < s$) with $g = (g_j)_{j < s} \in (0, 1]^{s-1}$ ($\beta_v = \log g_j$ for $v \in E_j$) and recompute block $E_s$ along $g = \alpha\mathbf{1}$ to obtain a differentiable cache $\mathrm{KV}(E_s; g)$.
Substituting $\mathrm{KV}(E_s; g)$ for $\mathrm{KV}(E_s)$ in $\mathrm{KV}(\mathcal{E})$ defines $F^{(s)}(g) = \log p_\theta(h_{\mathrm{draft}} \mid q, \mathrm{KV}(\mathcal{E} \setminus \{E_s\}), \mathrm{KV}(E_s; g))$, and differentiating \wrt $\beta_v$ propagates attribution via the chain rule along $E_j \to \mathrm{KV}(E_s) \to h_{\mathrm{draft}}$:
\begin{equation}
\begin{aligned}
    G_{j \to s}
    &= \int_0^1 \frac{1}{\alpha} \sum_{v \in E_j} \\
    &\quad \left.\left\langle \frac{\partial F^{(s)}}{\partial \mathrm{KV}(E_s)},\,
    \frac{\partial \mathrm{KV}(E_s; g)}{\partial \beta_v} \right\rangle\right|_{g=\alpha\mathbf{1}} \mathrm{d}\alpha,
\end{aligned}
    \label{eq:suppl_chain_path}
\end{equation}
for $j < s$, evaluated with the quartic quadrature in \cref{eq:suppl_quartic_ig}.
Summing signed path scores across seeds gives each earlier block's prerequisite score:
\begin{equation}
    G_j = \sum_{s \in \mathcal{S}:\, j < s} G_{j \to s}.
    \label{eq:suppl_chain_agg}
\end{equation}

\noindent\textbf{Candidate gating and budget reallocation.}
Among out-of-window blocks preceding the active window with $G_j > 0$ (excluding $E_1$), we select up to two top-scoring candidates from distinct events to form $\mathcal{C}$.
When the first-hop seed sum is positive and the relative gain satisfies
\begin{equation}
    r = \frac{\sum_{j \in \mathcal{C}} G_j}{\sum_{s \in \mathcal{S}} A_{h_{\mathrm{draft}}, s}} \ge \tau_{\mathrm{chain}},
    \qquad \tau_{\mathrm{chain}} = 0.025,
    \label{eq:suppl_chain_ratio}
\end{equation}
we shift 8 frames from the 16-frame recent reservation window (\cref{sec:method_verify}) to $\mathcal{C}$, giving $48$ first-hop $+ 8$ recent $+ 8$ chained frames under the same visual token budget; otherwise we keep the standard $48 + 16$ split so queries without strong early-history links remain unchanged.

\begin{table}[!t]
    \centering
    \footnotesize
    \setlength{\tabcolsep}{5.5pt}
    \renewcommand{\arraystretch}{1.12}
    \setlength{\aboverulesep}{0.2ex}
    \setlength{\belowrulesep}{0.2ex}
    \caption{\textbf{Out-of-window (OOW) history linking on StreamArena HR (L3, L4)} under the same scoring context and 64-frame budget. We report selection cost (s) and accuracy (\%, $\uparrow$); \textbf{bold} / \underline{underline}: 1st / 2nd per backbone.}
    \label{tab:suppl_chain_retrieval}
    \begin{adjustbox}{max width=\linewidth}
        \begin{tabular}{l c cc}
            \toprule
            \multirow{2}{*}{Method} & \multirow{2}{*}{\shortstack{Selection\\Cost (s)}} & \multicolumn{2}{c}{\textbf{StreamArena: HR}} \\
            \cmidrule(l){3-4}
            & & L3 ($\uparrow$) & L4 ($\uparrow$) \\
            \midrule
            \rowcolor{isabelline}
            \multicolumn{4}{c}{\textit{Qwen3-VL-8B (Fixed Active Window)}} \\
            \midrule
            In-Window IG Only & 1.59 & 15.8 & \underline{13.7} \\
            + OOW Uniform & 1.61 & \underline{16.8} & 12.6 \\
            + OOW Feature Similarity & 1.59 & \textbf{18.5} & \underline{13.7} \\
            \rowcolor{lightblue}
            \textbf{+ OOW Chain Attribution} & 3.16 & 16.3 & \textbf{14.8} \\
            \midrule
            \rowcolor{isabelline}
            \multicolumn{4}{c}{\textit{Qwen2.5-VL-7B (Fixed Active Window)}} \\
            \midrule
            In-Window IG Only & 1.60 & 14.1 & 9.3 \\
            + OOW Uniform & 1.50 & 13.6 & \underline{9.9} \\
            + OOW Feature Similarity & 1.53 & \textbf{14.7} & \underline{9.9} \\
            \rowcolor{lightblue}
            \textbf{+ OOW Chain Attribution} & 2.89 & \textbf{14.7} & \textbf{11.0} \\
            \bottomrule
        \end{tabular}
    \end{adjustbox}
\end{table}

\noindent\textbf{Empirical comparison on StreamArena HR.}
\Cref{tab:suppl_chain_retrieval} compares two-hop chain attribution against In-Window IG Only, uniform early sampling (+ OOW Uniform), and seed-to-history event-descriptor matching (+ OOW Feature Similarity) on StreamArena HR L3 and L4, with all OOW variants sharing the same $48 + 8 + 8$ frame split.
Even without two-hop propagation, single-hop InMem (In-Window IG Only) already outperforms every training-free baseline in \cref{tab:main} on L3, L4, and full StreamArena HR.
On the full HR split, single-hop InMem reaches 19.8\% on Qwen3-VL-8B and 13.9\% on Qwen2.5-VL-7B, compared with 14.5\% (CoRDS) and 10.5\% (FluxMem) for the strongest baselines in \cref{tab:main}.
Chain attribution is the only OOW variant that consistently improves over In-Window IG Only across every split and backbone, with larger gains on the longer L4 horizon (+1.1\% on Qwen3-VL-8B and +1.7\% on Qwen2.5-VL-7B) where early prerequisite events most often fall outside the active window.
It ranks first on L4 for both backbones and on L3 for Qwen2.5-VL-7B.
By contrast, uniform sampling degrades L4 accuracy on Qwen3-VL-8B, while feature similarity leads on Qwen3-VL-8B L3 yet yields no L4 gain on Qwen3-VL-8B and trails chain attribution on L4 across both backbones, as visual similarity to in-window seeds can diverge from query relevance.
In terms of runtime, two-hop chain attribution incurs 1--2~s of additional query-time selection latency compared with single-hop attribution and the heuristic OOW baselines.

\noindent\textbf{Case study on two-hop chain attribution.}
\Cref{fig:suppl_oow_case} compares + OOW Feature Similarity and + OOW Chain Attribution on a StreamArena HR L4 query (Qwen2.5-VL-7B) whose target evidence occurred over 45~min before the question, outside the active window.
Starting from identical in-window seeds, feature similarity retrieves visually repetitive scenes and misses the early conversation, whereas two-hop chain attribution locates the relevant out-of-window interval and answers the query correctly.

\subsection{Scaling Across Visual Token Budgets}
\label{sec:suppl_budget_scaling}
\begin{figure}[!t]
    \centering
    \includegraphics[width=0.98\linewidth]{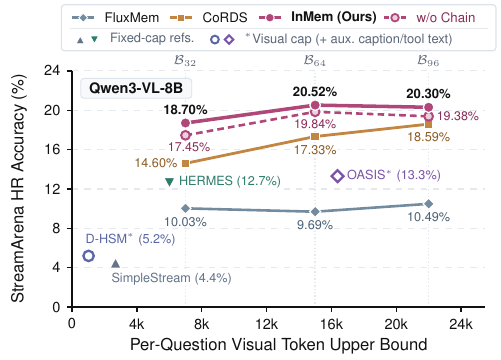}
    \caption{\textbf{Visual budget scaling on Qwen3-VL-8B (StreamArena HR).} Curves compare InMem (solid: default; dashed: single-hop \textit{w/o Chain}), CoRDS~\cite{cords2026}, and FluxMem~\cite{fluxmem} at matched budgets ($\mathcal{B}_{32}\!\approx\!7\text{k}$, $\mathcal{B}_{64}\!\approx\!15\text{k}$, $\mathcal{B}_{96}\!\approx\!22\text{k}$). Scatter points show the remaining \cref{tab:main} baselines at their visual token caps (two-round cumulative for OASIS$^{\ast}$); hollow markers ($^{\ast}$) exclude extra caption, summary, and tool text.}
    \label{fig:suppl_budget_qwen3}
\end{figure}
\begin{figure}[!t]
    \centering
    \includegraphics[width=0.98\linewidth]{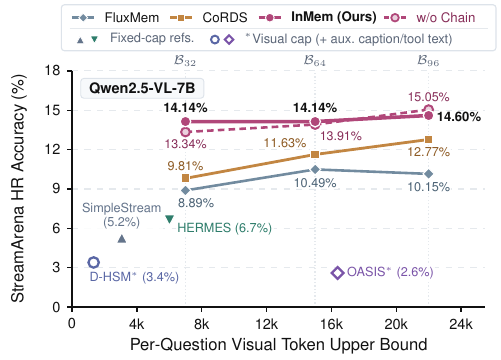}
    \caption{\textbf{Visual budget scaling on Qwen2.5-VL-7B (StreamArena HR).} Same matched-budget curves and visual-cap scatter convention as \cref{fig:suppl_budget_qwen3}; hollow markers ($^{\ast}$) exclude extra caption, summary, and tool text.}
    \label{fig:suppl_budget_qwen25}
\end{figure}
To examine how streaming memory scales with visual capacity, we compare InMem with CoRDS~\cite{cords2026} and FluxMem~\cite{fluxmem} across three matched per-question visual token budgets ($\mathcal{B}_N$ for $N \in \{32, 64, 96\}$, calibrated to the token cap of native causal $N$-frame uniform sampling per backbone) on StreamArena HR for Qwen3-VL-8B (\cref{fig:suppl_budget_qwen3}) and Qwen2.5-VL-7B (\cref{fig:suppl_budget_qwen25}).
We plot scaling curves for CoRDS and FluxMem because their active visual memory maps directly to a matched per-question token cap, whereas the other baselines either use fixed window/cache settings (SimpleStream~\cite{simplestream}, HERMES~\cite{hermes}) or invoke auxiliary captioning, summarization, and tool calls (OASIS~\cite{oasis}, D-HSM~\cite{dhsm}) that preclude strictly budget-matched scaling; for reference, all four are overlaid as scatter points at their configuration-derived visual token upper bounds.
CoRDS and FluxMem are re-evaluated under the same per-question visual token caps as InMem using the official Gemini 3.1 Pro judge (\cref{sec:suppl_impl_baselines}).

Across \cref{fig:suppl_budget_qwen3,fig:suppl_budget_qwen25}, InMem outperforms all compared methods at every visual budget on both backbones, and already surpasses CoRDS and FluxMem at $\mathcal{B}_{96}$ even under the tightest $\mathcal{B}_{32}$ cap.
Even without two-hop chain attribution (dashed \textit{w/o Chain} curve), single-hop InMem still exceeds every baseline at all budgets; adding chaining brings further gains across all budgets on Qwen3-VL-8B and under tighter caps ($\mathcal{B}_{32}$, $\mathcal{B}_{64}$) on Qwen2.5-VL-7B, whereas the looser $\mathcal{B}_{96}$ window on Qwen2.5-VL-7B lets single-hop slightly edge ahead.
Moreover, InMem remains stable as the window grows from $\mathcal{B}_{32}$ to $\mathcal{B}_{96}$ (varying by less than 2~pp on Qwen3-VL-8B and 0.5~pp on Qwen2.5-VL-7B), whereas CoRDS relies heavily on enlarging the budget to retain more compressed history.
This stability shows that InMem's gains stem from better query-time retrieval rather than a larger answering window, as attribution already concentrates the answer-relevant evidence within 32--64 frames.

\section{Additional Experiments}
\label{sec:suppl_more_benchmarks}

\subsection{Generalization Beyond the Qwen-VL Family}
\label{sec:suppl_additional_backbones}
\begin{table*}[!t]
    \centering
    \footnotesize
    \setlength{\tabcolsep}{1.7pt}
    \renewcommand{\arraystretch}{1.12}
    \setlength{\aboverulesep}{0.2ex}
    \setlength{\belowrulesep}{0.2ex}
    \caption{\textbf{Cross-family generalization on LLaVA-OneVision-2-8B-Instruct across OVO-Bench (BT), StreamArena (HR), and S-EMBER.} All scores are accuracies (\%, $\uparrow$) evaluated under the same causal video-only protocol as \cref{tab:main}. \textbf{Bold} / \underline{underline}: 1st / 2nd.}
    \label{tab:suppl_additional_backbones}
    \begin{adjustbox}{max width=\linewidth}
        \begin{tabular}{@{}l c c *{3}{c} >{\columncolor{white}[\tabcolsep][\dimexpr5pt-\tabcolsep\relax]}c @{\hspace{5pt}} *{4}{c} >{\columncolor{white}[\tabcolsep][\dimexpr5pt-\tabcolsep\relax]}c @{\hspace{5pt}} *{9}{c}@{}}
            \toprule
            \multirow{2}{*}{Method} & \multirow{2}{*}{Size} & \multirow{2}{*}{Frames} & \multicolumn{4}{c}{\textbf{OVO-Bench: BT}} & \multicolumn{5}{c}{\textbf{StreamArena: HR}} & \multicolumn{9}{c}{\textbf{S-EMBER: MCQ}} \\
            \cmidrule(lr){4-7}\cmidrule(lr){8-12}\cmidrule(l){13-21}
            & & & EPM & ASI & HLD & \textbf{Avg.} & L1 & L2 & L3 & L4 & \textbf{All} & LT & SA & COE & VDR & TOR & TD & OC & SAR & \textbf{All} \\
            \midrule
\rowcolor{isabelline}
\multicolumn{21}{c}{\textit{Training-Free Memory on LLaVA-OneVision-2-8B-Instruct~\cite{llavaov2}}} \\
\midrule
SimpleStream~\cite{simplestream}~\textsubscript{\textcolor{grey}{[arXiv 2026]}} & 8B & 4 & 55.6 & 53.4 & 26.3 & 45.1 & 8.8 & 7.9 & 8.7 & 8.2 & 8.3 & 14.3 & 18.0 & 7.1 & 22.9 & 27.6 & 17.9 & 34.0 & 11.1 & 17.7 \\
OASIS~\cite{oasis}~\textsubscript{\textcolor{grey}{[CVPR 2026]}} & 8B & 2~fps & 53.2 & 61.5 & 44.1 & 52.9 & 8.3 & 9.7 & 5.4 & 6.0 & 7.8 & 28.6 & \underline{32.1} & 12.7 & 43.6 & 29.5 & 29.1 & \textbf{35.6} & \textbf{15.2} & 28.7 \\
FluxMem~\cite{fluxmem}~\textsubscript{\textcolor{grey}{[CVPR 2026]}} & 8B & 1~fps & 54.9 & 60.1 & 16.1 & 43.7 & \underline{14.4} & \underline{10.9} & 7.6 & \underline{9.9} & \underline{10.7} & 15.6 & 22.2 & 10.9 & 37.0 & 31.3 & 28.9 & 33.2 & 11.4 & 24.1 \\
HERMES~\cite{hermes}~\textsubscript{\textcolor{grey}{[ACL 2026]}} & 8B & 0.5~fps & 53.2 & \textbf{66.9} & 8.6 & 42.9 & 10.5 & 8.8 & 8.2 & 6.0 & 8.4 & 23.3 & 27.5 & 11.0 & 43.7 & 30.3 & 24.7 & 32.5 & 12.4 & 26.0 \\
D-HSM~\cite{dhsm}~\textsubscript{\textcolor{grey}{[EMNLP Findings 2026]}} & 8B & 4 + text & 51.5 & 54.1 & \textbf{59.1} & \underline{54.9} & 10.5 & 8.5 & 8.2 & 5.5 & 8.2 & 13.9 & 16.6 & 12.4 & 26.9 & 21.4 & 19.1 & 34.9 & 11.1 & 19.2 \\
CoRDS~\cite{cords2026}~\textsubscript{\textcolor{grey}{[NeurIPS 2026]}} & 8B & 2~fps & \underline{61.3} & 64.2 & 21.0 & 48.8 & 9.4 & \underline{10.9} & \underline{9.2} & 5.5 & 9.1 & \underline{29.9} & 29.3 & \underline{12.9} & \underline{44.5} & \underline{33.0} & \underline{33.0} & \underline{35.3} & 9.5 & \underline{29.1} \\
\rowcolor{lightblue}
\textbf{Ours} & 8B & $\le$1~fps & \textbf{62.0} & \textbf{66.9} & \underline{44.6} & \textbf{57.8} & \textbf{17.1} & \textbf{17.9} & \textbf{18.5} & \textbf{11.0} & \textbf{16.4} & \textbf{44.5} & \textbf{46.6} & \textbf{17.3} & \textbf{64.5} & \textbf{38.4} & \textbf{40.6} & 35.0 & \underline{14.2} & \textbf{39.5} \\
\bottomrule
        \end{tabular}
    \end{adjustbox}
\end{table*}

The main results in \cref{tab:main} evaluate two models from the Qwen-VL series (Qwen2.5-VL-7B and Qwen3-VL-8B).
To test whether InMem transfers to a distinct MLLM family without retraining or backbone-specific redesign, \cref{tab:suppl_additional_backbones} evaluates InMem and all six training-free baselines from \cref{tab:main} across OVO-Bench (BT), StreamArena (HR), and S-EMBER using LLaVA-OneVision-2-8B-Instruct~\cite{llavaov2} under the same causal, video-only protocol and official prompts (\cref{sec:suppl_impl_baselines}).
InMem applies the same training-free streaming segmentation and 64-frame high-resolution verification pipeline without architectural changes.

Across all three benchmarks in \cref{tab:suppl_additional_backbones}, InMem achieves the highest overall accuracy while sampling at $\le$1~fps: 57.8\% on OVO-Bench BT (+2.9~pp over runner-up D-HSM), 16.4\% on StreamArena HR (+5.7~pp over FluxMem), and 39.5\% on S-EMBER (+10.4~pp over CoRDS).
It is the only method in the top two on all three OVO-Bench BT subtasks, ranks first across every StreamArena HR horizon L1--L4 (reaching 18.5\% \vs 9.2\% for CoRDS on L3), and leads six of the eight S-EMBER categories, including VDR (64.5\% \vs 44.5\%), SA (46.6\% \vs 32.1\%), and LT (44.5\% \vs 29.9\%).
These results show that decoder-space segmentation and attribution-guided verification transfer cleanly beyond the Qwen-VL family without relying on backbone-specific tuning.

\subsection{Additional Qualitative Case Studies}
\label{sec:suppl_case_studies}
\begin{figure*}[!b]
    \centering
    \includegraphics[width=\textwidth]{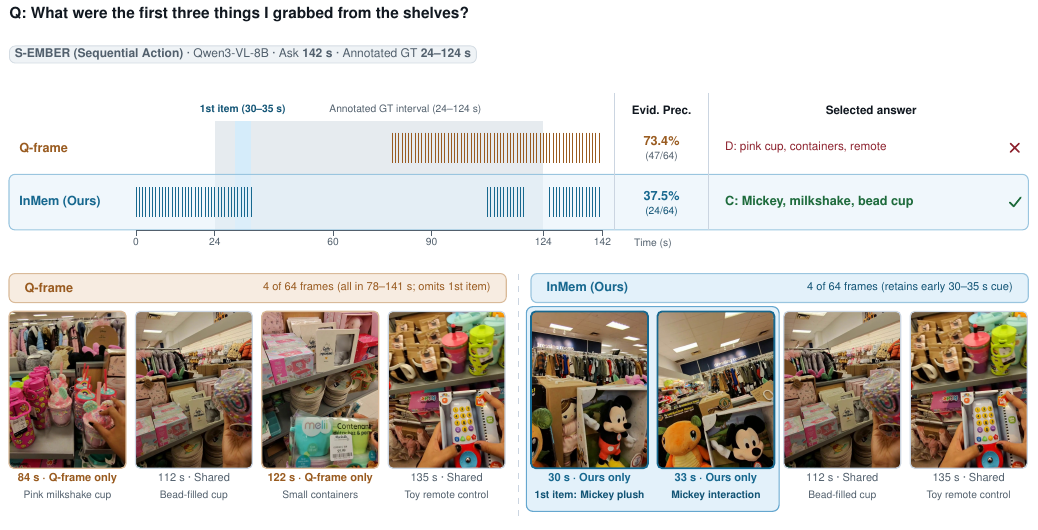}
    \caption{\textbf{Sequential-action frame selection on S-EMBER.}
    Under the same 64-frame setup as \cref{fig:case_study}, Q-frame concentrates all frames in 78--141~s (73.4\% Evid.\ Prec.) and misses the first grabbed item (30--35~s), whereas InMem retains the early Mickey Mouse cue alongside later interactions (37.5\% Evid.\ Prec.) to answer correctly.}
    \label{fig:suppl_case_seq_selection}
    \vspace*{74pt}
\end{figure*}

\begin{figure*}[!p]
    \centering
    \includegraphics[width=\textwidth]{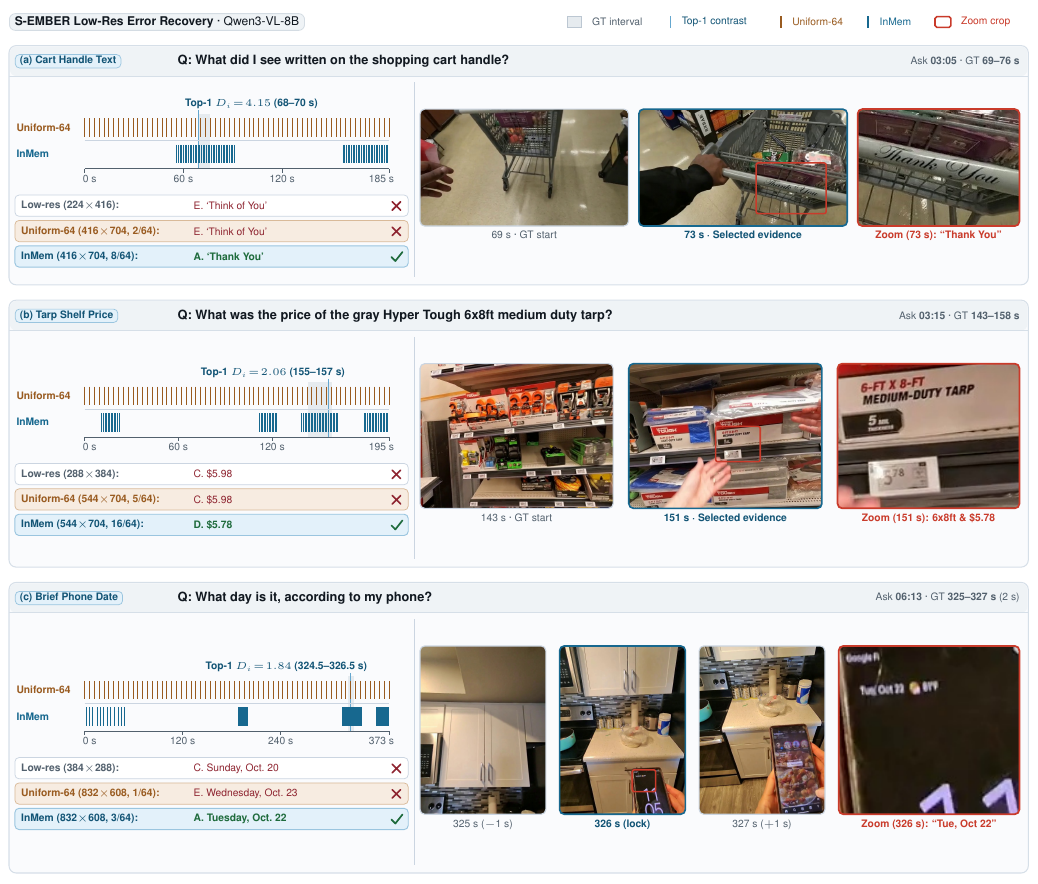}
    \caption{\textbf{Low-resolution error recovery on S-EMBER.}
    Across three fine-grained reading queries where the low-resolution draft is wrong, five-candidate contrastive attribution ranks the ground-truth region first so high-resolution verification recovers the exact text, whereas matched Uniform-64 remains incorrect.}
    \label{fig:suppl_case_lowres_recovery}
\end{figure*}

\begin{figure*}[!p]
    \centering
    \includegraphics[width=\textwidth]{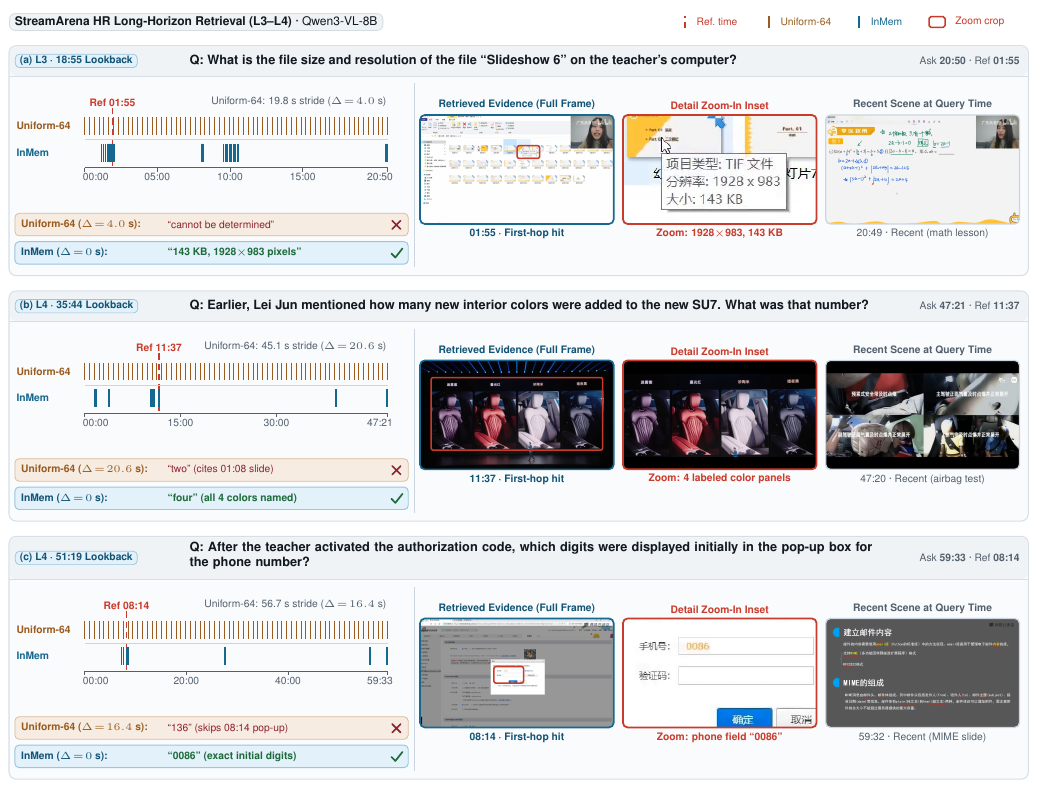}
    \caption{\textbf{Long-horizon fine-grained retrieval on StreamArena HR L3--L4.}
    Over 18:55--51:19 lookback gaps, Uniform-64 strides (19.8--56.7~s) skip brief target screens, whereas InMem's first-hop attribution hits each reference timestamp directly ($\Delta = 0$~s) despite unrelated query-time scenes.}
    \label{fig:suppl_case_hr_long_horizon}
\end{figure*}

To complement \cref{sec:case_study}, \cref{fig:suppl_case_seq_selection,fig:suppl_case_lowres_recovery,fig:suppl_case_hr_long_horizon} (placed at the end of the appendix) provide additional 64-frame qualitative examples on Qwen3-VL-8B across sequential cue coverage, low-resolution error recovery on S-EMBER, and long-horizon retrieval on StreamArena HR (L3--L4).
Compared with Q-frame and matched 64-frame uniform sampling (Uniform-64), InMem retrieves more relevant evidence frames (retaining early sequence cues, pinpointing brief fine-grained text after an incorrect low-resolution draft, and hitting target timestamps up to 51~min earlier), allowing high-resolution verification to recover the correct answers.

\subsection{Computational Cost (FLOPs) Comparison}
\label{sec:suppl_flops}
\begin{figure}[!t]
    \centering
    \includegraphics[width=0.98\linewidth]{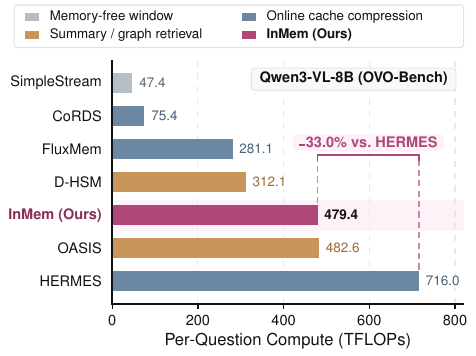}
    \caption{\textbf{Per-question computational cost on OVO-Bench (Qwen3-VL-8B).} Total compute (TFLOPs/question) required to complete a full question, averaged over OVO-Bench samples, for all seven training-free methods from \cref{tab:main} under default settings, sorted ascending and grouped by memory mechanism. InMem (479.4~TFLOPs) uses 33.0\% less compute than HERMES (716.0~TFLOPs) while staying within the range of existing streaming memory methods.}
    \label{fig:suppl_flops}
\end{figure}
To complement the latency and GPU memory ablations in \cref{sec:exp_efficiency}, \cref{fig:suppl_flops} compares per-question compute (TFLOPs/question), averaged over OVO-Bench samples, on Qwen3-VL-8B for InMem (final default configuration) and all six training-free baselines from \cref{tab:main} under their default settings (\cref{sec:suppl_impl_baselines}).
Each reported value measures the total compute across all stages required to complete a full question.
Compared with existing training-free memory methods, InMem's compute overhead is moderate and well within the range of prior work.
Its per-question cost (479.4~TFLOPs) is 33.0\% lower than the heaviest compression baseline HERMES~\cite{hermes}, slightly below OASIS~\cite{oasis}, and within $1.54\times$--$1.71\times$ of D-HSM~\cite{dhsm} and FluxMem~\cite{fluxmem}, with only memory-free SimpleStream~\cite{simplestream} and aggressive compression CoRDS~\cite{cords2026} sitting at substantially lower FLOPs.
Viewed alongside \cref{tab:main}, this bounded overhead supports consistent gains on long-horizon historical QA (StreamArena HR and S-EMBER), where lower-FLOPs methods such as SimpleStream and D-HSM drop sharply.
Moreover, InMem's batched prefill stages and independent $K_{\mathrm{IG}}=4$ attribution passes (\cref{sec:exp_efficiency,tab:budget_efficiency}) parallelize directly on GPUs, translating these TFLOPs into practical wall-clock latency.

\section{Low-Resolution Attribution for Candidate Comparison and Budgeted Selection}
\label{sec:suppl_contrast}
When a frozen MLLM produces an incorrect preliminary prediction from low-resolution caches, can attributions on those same caches still guide useful high-resolution reinspection?
Useful selection does not require a correct preliminary prediction: selection only needs to locate which temporal units drive the model's decision, even when coarse perception misreads the fine details.
To formalize when this holds under fixed low-resolution caches, \cref{sec:suppl_attr_foundation} first decomposes each prediction into per-unit contributions and an additive attribution surrogate.
Using this decomposition, \cref{sec:suppl_attr_mcq} shows why the multiple-choice score retains a unit's discriminative effect even when the preliminary prediction is wrong and connects it to a perturbation bound and budgeted selection objective; \cref{sec:suppl_attr_open} then derives the fixed-draft objective for open-ended queries.
Finally, \cref{sec:suppl_attr_emp} tests whether high-resolution reinspection corrects these low-resolution errors on S-EMBER.

\subsection{Shared Foundation: From Completeness to the Selection Surrogate}
\label{sec:suppl_attr_foundation}
Following \cref{sec:method_draft}, let $h$ be a fixed answer hypothesis, $i \in \{1, \dots, N\}$ index the gated temporal units $E_i$ in the active low-resolution context $\mathcal{E}$, and $g = (g_1, \dots, g_N)^{\top} \in [0, 1]^N$ denote their reading gates.
Under fixed low-resolution caches $\mathrm{KV}(\mathcal{E})$, let $F_h(g) = \log p_\theta(h \mid q, \mathrm{KV}(\mathcal{E}); g)$ be the gated log-likelihood; the exact integrated-gradient attribution~\cite{sundararajan2017ig} of unit $i$ along \mbox{$g(\alpha) = \alpha\mathbf{1}$} is
\begin{equation}
    A_{hi} = \int_{0}^{1} \frac{\partial F_h}{\partial g_i}(\alpha\mathbf{1})\,\mathrm{d}\alpha.
    \label{eq:suppl_ig_def}
\end{equation}
Each scored unit $E_i$ in $\mathcal{E}$ is a two-frame temporal unit from either the recent working window or an archived historical event (\cref{sec:suppl_impl_hyperparams}), with token gradients summed over $v \in E_i$ to form $A_{hi}$ (\cref{eq:ig_attr}) before computing $D_i$.
In the recent working window, units are scored individually, so a recent event may span multiple scored units.
For each archived event $e$ admitted into $\mathcal{E}$, its middle two-frame representative $r(e)$ supplies the event selection score $D_e^{\mathrm{proxy}} := D_{r(e)}$; although $r(e)$ covers two frames during low-resolution attribution, selecting it maps to the event's full original interval $[s_i, e_i] = [t_e^{\mathrm{start}}, t_e^{\mathrm{end}})$ (\cref{sec:method_streaming}) for high-resolution frame allocation.
To relate these per-unit attributions $A_{hi}$ to the full-access score $F_h(\mathbf{1})$, we first show how they decompose the total score change from zero access to full access.

\begin{lemma}[Completeness of Unit Attribution]
\label{lem:attr_completeness}
Along $g(\alpha) = \alpha\mathbf{1}$ ($\alpha \in (0, 1]$), suppose that the zero-access limit $F_h(\mathbf{0}) = \lim_{\alpha \to 0^+} F_h(\alpha\mathbf{1})$ is finite, that $\alpha \mapsto F_h(\alpha\mathbf{1})$ extends to an absolutely continuous function on $[0, 1]$, and that $F_h$ is differentiable at $\alpha\mathbf{1}$ for almost every $\alpha \in (0, 1)$ with integrable partial derivatives $\frac{\partial F_h}{\partial g_i}(\alpha\mathbf{1})$ on $(0, 1]$.
Then the exact integrated gradients in \cref{eq:suppl_ig_def} satisfy
\begin{equation}
    \sum_{i=1}^{N} A_{hi} = F_h(\mathbf{1}) - F_h(\mathbf{0}).
    \label{eq:suppl_completeness}
\end{equation}
\end{lemma}
\noindent\textbf{Proof.}
By the chain rule along $g(\alpha) = \alpha\mathbf{1}$, $\frac{\mathrm{d}}{\mathrm{d}\alpha} F_h(\alpha\mathbf{1}) = \sum_{i=1}^{N} \frac{\partial F_h}{\partial g_i}(\alpha\mathbf{1})$ for almost every $\alpha \in (0, 1)$; integrating both sides over $[0, 1]$ and exchanging the finite sum with the integral yields \cref{eq:suppl_completeness}. \hfill$\square$

For a nonzero baseline $g^{(0)} \neq \mathbf{0}$, using the path $g^{(0)} + \alpha(\mathbf{1} - g^{(0)})$ with displacement factor $(1 - g_i^{(0)})$ gives $F_h(\mathbf{1}) - F_h(g^{(0)})$; in practice, quartic quadrature (\cref{eq:suppl_quartic_ig}) approximates this integral at strictly positive nodes $\alpha_k > 0$.

Because re-evaluating $F_h(m)$ for every candidate subset $m = (m_1, \dots, m_N)^{\top} \in \{0, 1\}^N$ ($m_i = 1$ retains $E_i$) is impractical at query time, we use \cref{eq:suppl_completeness} to approximate $F_h(m)$ by summing the retained units' attributions onto the zero-access limit, defining the additive attribution surrogate
\begin{equation}
    \widetilde{F}_h(m) = F_h(\mathbf{0}) + \sum_{i=1}^{N} m_i A_{hi}.
    \label{eq:suppl_surrogate}
\end{equation}
By \cref{lem:attr_completeness}, $\widetilde{F}_h$ matches $F_h$ at both endpoints ($m = \mathbf{0}$ and $m = \mathbf{1}$); for partial masks, nonlinear cross-unit interactions in self-attention make it a linear approximation, not an exact identity.
Together, \cref{lem:attr_completeness} and \cref{eq:suppl_surrogate} express each hypothesis score through per-unit contributions $A_{hi}$, which the next two subsections turn into selection scores for multiple-choice and open-ended queries.

\subsection{Multiple-Choice Queries: Candidate-Contrast Score}
\label{sec:suppl_attr_mcq}
We first analyze multiple-choice QA, where each query provides $H = |\mathcal{H}| \ge 2$ candidate options (ordered as $h \in \{1, \dots, H\}$).
Although \cref{sec:suppl_attr_foundation} yields a per-unit attribution $A_{hi}$ for each candidate, any shift shared equally across all candidates leaves their relative comparisons unchanged.
We therefore stack unit $i$'s attributions into $\mathbf{a}_i = (A_{1i}, \dots, A_{Hi})^{\top} \in \mathbb{R}^{H}$ and remove their cross-candidate mean $\bar{A}_i = \frac{1}{H}\sum_{h=1}^{H} A_{hi}$ with the centering projector $P$:
\begin{equation}
    P = I_H - \frac{1}{H}\mathbf{1}_H\mathbf{1}_H^{\top}, \qquad
    \mathbf{v}_i = P\mathbf{a}_i.
    \label{eq:suppl_centering}
\end{equation}
Here $P$ removes the shared mean across candidates, so $\mathbf{v}_i$ keeps only the attribution component that separates options.
Stacking the full and surrogate scores from \cref{sec:suppl_attr_foundation} into $\mathbf{F}(g) = (F_1(g), \dots, F_H(g))^{\top}$ and $\widetilde{\mathbf{F}}(m) = (\widetilde{F}_1(m), \dots, \widetilde{F}_H(m))^{\top}$ lets us express $D_i$ (\cref{eq:disc_score}) directly in this zero-mean comparison space.

\begin{theorem}[Candidate-Comparison Geometry and Perturbation Bound]
\label{thm:contrast_bound}
Suppose \cref{lem:attr_completeness} holds for every candidate $h \in \{1, \dots, H\}$ ($H \ge 2$), and let $D_i$ be the score in \cref{eq:disc_score}.
Then:
\begin{enumerate}[leftmargin=*,nosep]
    \item \textbf{Norm and additive decomposition.}
    $D_i$ equals $\|\mathbf{v}_i\|_2 / \sqrt{H}$, and the centered full-access scores decompose additively over units:
    \begin{equation}
    \begin{aligned}
        D_i &= \sqrt{\frac{1}{H}\sum_{h=1}^{H}(A_{hi} - \bar{A}_i)^2}
            = \frac{\|\mathbf{v}_i\|_2}{\sqrt{H}}, \\
        P\mathbf{F}(\mathbf{1}) &= P\mathbf{F}(\mathbf{0}) + \sum_{i=1}^{N} \mathbf{v}_i.
    \end{aligned}
        \label{eq:suppl_geom_decomp}
    \end{equation}
    \item \textbf{Pairwise-difference identity.}
    Equivalently, $D_i^2$ sums the squared attribution differences over all candidate pairs $a < b$:
    \begin{equation}
        D_i^2 = \frac{1}{H^2}\sum_{a < b}(A_{ai} - A_{bi})^2.
        \label{eq:suppl_di_pairwise}
    \end{equation}
    \item \textbf{Perturbation from unselected units.}
    Let $\widetilde{\mathbf{M}}(m) = \bigl(\widetilde{F}_a(m) - \widetilde{F}_b(m)\bigr)_{a < b} \in \mathbb{R}^{\binom{H}{2}}$ collect the pairwise surrogate score differences across all pairs $a < b$.
    For any mask $m \in \{0, 1\}^N$, dropping the unselected units ($m_i = 0$) perturbs these pairwise surrogate differences according to
    \begin{equation}
    \begin{aligned}
        \frac{1}{H}\bigl\|\widetilde{\mathbf{M}}(\mathbf{1}) - \widetilde{\mathbf{M}}(m)\bigr\|_2
        &= \frac{1}{\sqrt{H}}\left\|\sum_{i:\, m_i = 0} \mathbf{v}_i\right\|_2 \\
        &\le \sum_{i:\, m_i = 0} D_i.
    \end{aligned}
        \label{eq:contrast_bound}
    \end{equation}
\end{enumerate}
\end{theorem}
\noindent\textbf{Proof.}
First, since the $h$-th entry of $\mathbf{v}_i = P\mathbf{a}_i$ is $A_{hi} - \bar{A}_i$, we have $\|\mathbf{v}_i\|_2^2 = \sum_{h=1}^{H}(A_{hi} - \bar{A}_i)^2 = H D_i^2$, so $D_i = \|\mathbf{v}_i\|_2 / \sqrt{H}$; stacking \cref{eq:suppl_completeness} over $h$ gives $\mathbf{F}(\mathbf{1}) = \mathbf{F}(\mathbf{0}) + \sum_{i=1}^{N}\mathbf{a}_i$, and left-multiplying by $P$ yields \cref{eq:suppl_geom_decomp}.
Second, for any $\mathbf{x} \in \mathbb{R}^{H}$ with $\mathbf{y} = P\mathbf{x}$ (so $\sum_{a=1}^{H} y_a = 0$), writing $x_a - x_b = y_a - y_b$ gives
\begin{equation*}
\begin{aligned}
    \sum_{a < b}(x_a - x_b)^2
    &= \frac{1}{2}\sum_{a,b=1}^{H}(y_a - y_b)^2 \\
    &= H\sum_{a=1}^{H} y_a^2
    = H\|P\mathbf{x}\|_2^2.
\end{aligned}
\end{equation*}
Setting $\mathbf{x} = \mathbf{a}_i$ and dividing by $H^2$ yields \cref{eq:suppl_di_pairwise}.
Third, by \cref{eq:suppl_surrogate}, $\mathbf{u} = \widetilde{\mathbf{F}}(\mathbf{1}) - \widetilde{\mathbf{F}}(m) = \sum_{i:\, m_i = 0}\mathbf{a}_i$ satisfies $\widetilde{M}_{ab}(\mathbf{1}) - \widetilde{M}_{ab}(m) = u_a - u_b$ and $P\mathbf{u} = \sum_{i:\, m_i = 0}\mathbf{v}_i$.
Applying the second-step identity to $\mathbf{u}$, dividing by $H^2$, and taking square roots gives the equality in \cref{eq:contrast_bound}, and the triangle inequality $\bigl\|\sum_{i:\, m_i = 0}\mathbf{v}_i\bigr\|_2 \le \sum_{i:\, m_i = 0}\|\mathbf{v}_i\|_2 = \sqrt{H}\sum_{i:\, m_i = 0} D_i$ yields the upper bound. \hfill$\square$

Here, \cref{lem:attr_completeness} connects $\{\mathbf{v}_i\}$ back to the exact centered full-access scores $P\mathbf{F}(\mathbf{1})$, whereas \cref{eq:contrast_bound} bounds perturbations inside the additive surrogate $\widetilde{\mathbf{F}}(m)$ for partial masks.

\Cref{thm:contrast_bound} shows why a wrong preliminary prediction does not prevent useful selection.
In \cref{eq:suppl_geom_decomp}, which option the model picks from $P\mathbf{F}(\mathbf{1})$ depends on adding up $P\mathbf{F}(\mathbf{0})$ and all unit effects $\mathbf{v}_i$, so their directions matter and can outweigh one another.
In contrast, $D_i = \|\mathbf{v}_i\|_2 / \sqrt{H}$ looks only at how large a single unit's effect is, regardless of which option it favors.
Thus a unit can still get a high score $D_i$ when the preliminary prediction is wrong, either because low-resolution cues make the unit favor a wrong option, or because its support for the right option is outweighed by other units or by $P\mathbf{F}(\mathbf{0})$.
With two options ($H = 2$), for example, $D_i = |A_{1i} - A_{2i}| / 2$: reversing which option the unit favors flips the sign of $A_{1i} - A_{2i}$ without changing $D_i$.
Choosing the wrong option at low resolution therefore does not stop a relevant unit from being selected; whether high-resolution reinspection fixes the answer is tested in \cref{sec:suppl_attr_emp}.

For a given query, the sum $\sum_{i=1}^{N} D_i$ across all scored units is constant, so minimizing the perturbation bound in \cref{eq:contrast_bound} over any feasible mask set $\mathcal{M}_{\mathcal{B}}$ is equivalent to maximizing the retained score sum:
\begin{equation}
    \operatorname*{arg\,min}_{m \in \mathcal{M}_{\mathcal{B}}}
    \sum_{i=1}^{N} (1 - m_i) D_i
    =
    \operatorname*{arg\,max}_{m \in \mathcal{M}_{\mathcal{B}}}
    \sum_{i=1}^{N} m_i D_i,
    \label{eq:suppl_budget_obj}
\end{equation}
which recovers \cref{eq:surrogate_opt}.
When all units have equal reloading cost and the budget fixes the selection size to $K$, \cref{eq:suppl_budget_obj} reduces to picking the top-$K$ units by $D_i$.
In our pipeline (\cref{sec:method_verify} and \cref{sec:suppl_impl_hyperparams}), recent-window reservation, cross-event diversity, intra-block expansion, and per-question budget caps determine $\mathcal{M}_{\mathcal{B}}$ and the practical frame allocation; \cref{eq:suppl_budget_obj} thus explains how $D_i$ prioritizes units under these constraints.

\subsection{Open-Ended Extension: Fixed-Draft Selection}
\label{sec:suppl_attr_open}
We next turn to open-ended QA, where no predefined candidate set $\mathcal{H}$ is available and the model instead generates a brief list of answer elements $h_{\mathrm{draft}}$ from the low-resolution context (capped at 24 tokens; \cref{sec:method_draft} and \cref{tab:suppl_hyperparams}) as a fixed attribution target.
Although \cref{lem:attr_completeness} and the additive attribution surrogate (\cref{eq:suppl_surrogate}) still hold for this single hypothesis $h_{\mathrm{draft}}$, setting $H = 1$ in \cref{sec:suppl_attr_mcq} yields $P = 0$ and $D_i = 0$ identically, so the multiple-choice score cannot be reused directly.

In \cref{eq:suppl_surrogate}, the first term $F_{h_{\mathrm{draft}}}(\mathbf{0})$ is a constant independent of the mask $m$, so maximizing $\widetilde{F}_{h_{\mathrm{draft}}}(m)$ over $\mathcal{M}_{\mathcal{B}}$ directly gives
\begin{equation}
    \operatorname*{arg\,max}_{m \in \mathcal{M}_{\mathcal{B}}}
    \widetilde{F}_{h_{\mathrm{draft}}}(m)
    =
    \operatorname*{arg\,max}_{m \in \mathcal{M}_{\mathcal{B}}}
    \sum_{i=1}^{N} m_i A_{h_{\mathrm{draft}}, i},
    \label{eq:suppl_open_opt}
\end{equation}
which yields the signed score $D_i = A_{h_{\mathrm{draft}}, i}$ in \cref{eq:surrogate_opt}.
A positive $A_{h_{\mathrm{draft}}, i}$ indicates a positive integrated contribution to $F_{h_{\mathrm{draft}}}$ along the shared gating path, whereas a negative value indicates a negative integrated contribution.
Keeping the sign therefore prioritizes visual units with positive contributions to $\widetilde{F}_{h_{\mathrm{draft}}}$ for high-resolution reinspection.
Because scores can be negative, selecting at most $K$ units omits negative-scoring units, whereas selecting exactly $K$ units ranks all units by $A_{h_{\mathrm{draft}}, i}$ under the allocation rules in \cref{sec:method_verify} and \cref{sec:suppl_impl_hyperparams}.

\subsection{Empirical Conditional Recovery Analysis}
\label{sec:suppl_attr_emp}
\begin{figure}[!t]
    \centering
    \includegraphics[width=0.98\linewidth]{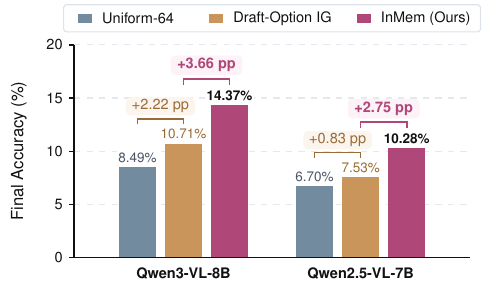}
    \caption{\textbf{Final accuracy on the S-EMBER low-resolution error subset.} We evaluate InMem (multi-candidate contrast), Draft-Option IG (single-option log-probability attribution magnitude for the low-resolution predicted option), and Uniform-64 on the same multiple-choice error subset (6,136 of 9,448 questions on Qwen3-VL-8B and 6,653 on Qwen2.5-VL-7B) where InMem's low-resolution option letter was incorrect, using identical final prompts and per-question visual token caps.}
    \label{fig:suppl_cond_recovery}
\end{figure}
To test whether low-resolution attribution guides useful reinspection after an initial mistake, we isolate the S-EMBER five-way multiple-choice questions (out of 9,448) answered incorrectly in InMem's low-resolution pass.
On this error subset, we compare InMem against two controls: uniform 64-frame sampling (Uniform-64), an unguided high-resolution baseline separating guided selection from higher resolution alone, and \emph{Draft-Option IG}, a single-option multiple-choice attribution ablation.
All three methods share the same frozen backbone, final prompt, greedy decoding, and per-question visual token cap (matching the cap does not imply identical actual token usage).
The error subset is defined by the option letter $\hat{h}$ generated in the low-resolution pass, distinct from the candidate-score argmax analyzed in \cref{sec:suppl_attr_mcq}.

\Cref{fig:suppl_cond_recovery} confirms that low-resolution attribution remains effective for high-resolution frame selection even after an initial mistake.
Under the same visual token cap, InMem outperforms unguided Uniform-64 on both backbones, lifting recovery by +5.88~pp on Qwen3-VL-8B and +3.58~pp on Qwen2.5-VL-7B, with gains up to +14.29~pp on visual detail recall (VDR).

To isolate explicit cross-candidate contrast aggregation (\cref{sec:suppl_attr_mcq}), Draft-Option IG replaces $D_i$ (\cref{eq:suppl_geom_decomp}) with the single-option attribution magnitude $|A_{\hat{h}i}|$ computed from the same gated log-probability target $F_{\hat{h}}(g)$ (\cref{sec:suppl_attr_foundation}) for the low-resolution draft option $\hat{h}$, with the rest of the pipeline unchanged.
Because $F_{\hat{h}}(g)$ retains full-vocabulary softmax normalization, Draft-Option IG still includes implicit vocabulary-level competition in its gradient; the ablation specifically removes computing separate per-candidate attributions and aggregating their cross-candidate dispersion.
In \cref{fig:suppl_cond_recovery}, this single-option variant still improves over Uniform-64 on both backbones, but trails InMem by 3.66~pp on Qwen3-VL-8B and 2.75~pp on Qwen2.5-VL-7B.
Explicit cross-candidate contrast aggregation therefore accounts for over 60\% of InMem's recovery gain over Uniform-64 on each backbone, empirically supporting \cref{thm:contrast_bound}.
As a scope note, these results measure end-to-end reinspection accuracy, whereas \cref{thm:contrast_bound} characterizes only the low-resolution selection score without guaranteeing ground-truth localization or correction rates.

\clearpage

\end{document}